\documentclass[10pt,twocolumn,letterpaper]{article}

\usepackage[pagenumbers]{cvpr}
\makeatletter

\patchcmd{\abstract}{\vspace*{12pt}}{\vspace*{4pt}}{}{\PackageError{main}{abstract patch failed}{}}
\makeatother

\usepackage[dvipsnames]{xcolor}
\usepackage{etoolbox}
\usepackage{xspace}
\usepackage{graphicx}
\usepackage{pgfplots}
\usepackage{url}
\usepackage[normalem]{ulem}
\usepackage{twemojis}
\usepackage{comment}
\usepackage{graphicx}
\usepackage{multirow}
\usepackage{tabularx}
\usepackage{tcolorbox}
\usepackage{etoc}
\usepgfplotslibrary{groupplots}
\usetikzlibrary{calc,patterns}
\pgfplotsset{compat=1.18}

\newcommand{\myparagraph}[2][0.5]{\vspace{#1em}\noindent{\bf #2}}

\AtBeginDocument{\etocdepthtag.toc{main}}

\newcolumntype{L}{>{\raggedright\arraybackslash}X}
\newcommand{\ph}[1]{\texttt{\{#1\}}}
\newtcolorbox{promptbox}[3][]{colback=gray!12, colframe=black, colbacktitle=black, coltitle=white, coltext=black,
	boxrule=0.5pt, arc=2pt, left=3pt, right=3pt, top=2pt, bottom=2pt, toptitle=1.5pt, bottomtitle=1.5pt,
	fonttitle=\scriptsize\bfseries, fontupper=\scriptsize, before upper={\setlength{\parskip}{2pt}},
	before skip=0pt, after skip=4pt, title={#2\hfill{\mdseries #3}}, #1}

\makeatletter
\newwrite\supp@aux
\newcommand{\suppcitations}{%
	\if@filesw
		\immediate\openout\supp@aux=suppbib.aux
		\immediate\write\supp@aux{\string\bibstyle{ieeenat_fullname}}%
	\fi
	\gdef\@extra@b@citeb{@S}%
	\renewcommand{\citenumfont}[1]{S##1}%
	\let\supp@sortcites\NAT@sort@cites
	\def\NAT@sort@cites##1{\let\supp@mainaux\@auxout\let\@auxout\supp@aux\supp@sortcites{##1}\let\@auxout\supp@mainaux}%
}
\newcommand{\suppbibliography}[1]{%
	\if@filesw
		\immediate\write\supp@aux{\string\bibdata{#1}}%
		\immediate\write\@auxout{\gdef\string\@extra@binfo{@S}}%
	\fi
	\renewcommand{\bibnumfmt}[1]{[S##1]}%
	\@input@{suppbib.bbl}%
	\if@filesw\immediate\write\@auxout{\gdef\string\@extra@binfo{}}\fi
}
\makeatother

\newcommand{\lvlmslong}{Large Vision-Language Models\xspace}
\newcommand{\lvlms}{LVLMs\xspace}
\newcommand{\ours}{DescripTok\xspace}
\newcommand{\describer}{$\mathcal{D}$escriber\xspace}
\newcommand{\encoder}{$\mathcal{E}$ncoder\xspace}

\def\onedot{.\xspace}
\def\eg{e.g\onedot}
\def\Eg{E.g\onedot}
\def\ie{i.e\onedot}

\definecolor{cvprblue}{rgb}{0.21,0.49,0.74}
\usepackage[pagebackref,breaklinks,colorlinks,allcolors=cvprblue]{hyperref}

\def\confName{CVPR}
\def\confYear{2027}

\title{\ours: Making Vision Tokens Human-Readable}

\author{
Amin Parchami-Araghi\textsuperscript{1}\hspace{1.75em}Sukrut Rao\textsuperscript{1}\hspace{1.75em}Thomas Wimmer\textsuperscript{1,2}\hspace{1.75em}Jonas Fischer\textsuperscript{1}\hspace{1.75em}Bernt Schiele\textsuperscript{1}\\
\textsuperscript{1}Max Planck Institute for Informatics, Saarland Informatics Campus\hspace{1.75em}\textsuperscript{2}ETH Zurich\\
{\tt\small \href{https://m-parchami.github.io/DescripTok/}{\textcolor{magenta}{m-parchami.github.io/DescripTok}}}
}

\begin{document}
\twocolumn[{%
\renewcommand\twocolumn[1][]{#1}%
\maketitle
\vspace{-0.8cm}
\begin{center}
    \captionsetup{type=figure}
    \includegraphics[width=\textwidth]{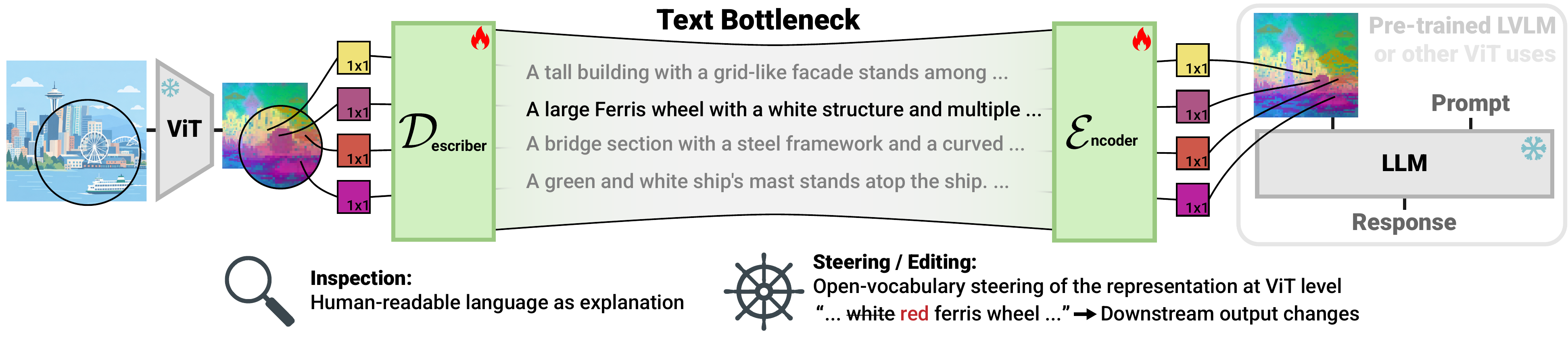}\par
    \vspace{-0.25cm}
    \caption{\textbf{Making vision tokens human-readable with a text bottleneck.} We propose a text bottleneck that provides a human-readable description for every vision token. In addition to an interpretable explanation, it allows steering visual representations and downstream LLMs' perception in natural language, and can even be used for dense tasks such as open-vocabulary segmentation.
    }
    \label{fig:teaser}
\end{center}

}]
\begin{abstract}
Large Vision-Language Models (LVLMs) have shown remarkable performance across many visual understanding tasks, yet their visual representations remain opaque. Having transparency on these representations is particularly important since these models may hallucinate and produce incorrect or even unsafe responses. Efforts have aimed to interpret these representations, \eg, by extracting concepts using probes or by mapping them to bags of words. Yet, the interpretability of such explanations and thus their utility for understanding and controlling the representation remain limited. In this work, we propose \ours, a learnable text bottleneck that makes the semantics of opaque vision tokens human-readable by representing each visual token as a free-form natural language description. To this end, we propose a novel text bottleneck consisting of a token describer and a token encoder, along with a learning paradigm that provides interpretable and expressive text descriptions. We show that \ours enables significantly improved fine-grained inspection of visual tokens as well as open-vocabulary steering of visual representations, while retaining competitive performance on downstream tasks when applied to vision encoders of Qwen2.5-VL-7B or InternVL3.5-8B. Beyond \lvlms, we show that \ours can be applied to state-of-the-art vision encoders to perform tasks such as open-vocabulary segmentation. In summary, \ours{} enables fine-grained natural language descriptions that enable human interpretation and control of opaque vision representations.
\end{abstract}

\section{Introduction}
\label{sec:introduction}
\lvlmslong (LVLMs) have proven effective across a wide range of visual understanding tasks, including image captioning, visual question answering (VQA), and retrieval \cite{liu2023InstructTune,chen2024internvl,dai2023instructblip,Qwen-VL}. However, they can also suffer from hallucinations~\cite{zhang2026hallucination}, struggle with detailed questions and visual grounding~\cite{gong2026saliency}, and even generate unsafe responses~\cite{azulay2026jailbreaking,hu2025vlsbench}. As the perception capabilities of these models rely on the inferred visual features, it is crucial to understand and, for steering model behavior, control the information embedded within these opaque representations.

Several methods have been proposed to interpret visual features, from learning probes for specific concepts \citep{kim2018interpretability,koh2020concept,benou2025salfcbm}, to projecting tokens into the vocabulary space \citep{nostalgebraist2020logitlens,krojer2026latentlens,feucht2026ocrheads}, to discovering concepts without supervision using sparse autoencoders (SAEs) \citep{rao2024discover,lim2024sparse,wittenmayer2026cfm}. These methods all provide explanations that are
\textit{lists} of concepts, and are thus limited in what they can express. For example, an explanation may \textit{at best} look like \{`cat', `black', `fur', `eyes'\}, which does not encode relations and richer semantics of natural language, such as `fur of a cat staring with its black eyes'. For an explanation to be useful, it must be \emph{expressive in semantics}, \ie, capturing what is encoded in the representation, and \emph{human interpretable}, \ie, communicating it in a form the user can directly understand and interact with.
Constructing such an explanation therefore remains an open challenge.

In this work, we propose \textbf{\ours}, a method that encodes the visual tokens of \lvlms through an expressive \textit{text description bottleneck}. Specifically, we train a visual token \describer, a lightweight language model that translates every visual token into a free-form text description, and a token \encoder that reconstructs the original token from this description (see \cref{fig:teaser}). The reconstructed tokens are then fed to the downstream LLM in place of the original ones. As a result, each token's description is human-readable, and, by construction, the information the LLM receives about a token must be encoded in an expressive manner within the text. This also makes the representation directly steerable, since editing the text edits the token representation.
Our approach also extends beyond \lvlms, providing a language interface for existing vision foundation models.

\noindent Our \textbf{contributions} are as follows:
\begin{itemize}
    \item We reframe human-interpretable bottlenecks as free-form language explanations as opposed to fixed vocabulary structures to capture the complex relations of real images.

    \item We propose \ours, a per-token auto-encoder with natural language as the latent representation, that reconstructs visual tokens with high fidelity while providing interpretable text descriptions to the user, and fits seamlessly into modern \lvlms.

    \item We introduce a learning procedure that refines token-level descriptions without external supervision using a cycle-consistency loss.

    \item We demonstrate how \ours enables new ways of interacting with visual representations: open-vocabulary steering of LVLMs is as simple as editing the text for each token, and tasks such as open-vocabulary segmentation are done by simply looking up words in the text descriptions of a vision foundation model.
\end{itemize}

We apply \ours to ViTs of modern \lvlms such as Qwen2.5-VL-7B~\cite{bai2025qwen25vl} and InternVL3.5-8B~\cite{wang2025internvl35}, as well as vision foundation models such as DINOv3~\cite{siméoni2025dinov3}. We find that \ours yields texts that are significantly more interpretable (\cref{sec:results-qual}) and expressive (\cref{sec:results-reconstruction}) than prior work, which we corroborate via a user study (\cref{sec:results-study}). When used as a bottleneck for \lvlms, without changing the LLM, \ours retains most of the original downstream VQA performance (\cref{sec:results-vqa}), while providing strong open-vocabulary steering capabilities (\cref{sec:results-steering}). Lastly, \ours readily extends to existing vision foundation models such as DINOv3, allowing for strong open-vocabulary semantic segmentation by simply inspecting the descriptions (\cref{sec:results-dino}).

\begin{figure*}[h!]
    \centering
    \includegraphics[width=\linewidth]{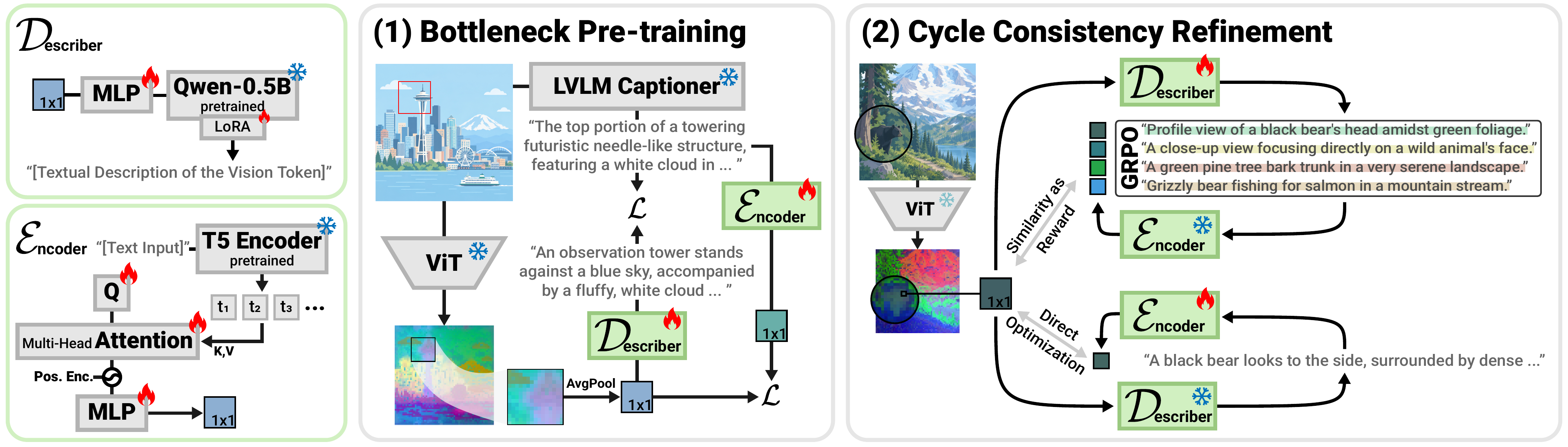}
    \caption{\textbf{Overview of \ours.} On the left, we show the architecture of our proposed token \describer and token \encoder, where the \describer takes a single visual token and describes it in natural text, while the \encoder reconstructs the token given a text description. On the right, we show our two-stage training setup, starting with pretraining, where we collect (pooled-token, description) pairs from an existing LVLM model and use them to pretrain our \describer and \encoder modules. Afterward, our self-supervised refinement stage (right) alternately improves the \describer and \encoder to better describe and reconstruct visual tokens.
    }
    \label{fig:method}
\end{figure*}
\section{Related Work}

\myparagraph{\lvlmslong}~\cite{liu2023InstructTune,dai2023instructblip,chen2024internvl,bai2025qwen3vl}
enable solving visual understanding tasks, such as reasoning or answering questions about images~\cite{tong2024cambrian,tong2024eyes,Li2023pope}. Conventional \lvlms utilize vision encoders to process images into visual tokens, which are processed by a downstream large language model (LLM) alongside the text prompt for providing the response. Once trained on large-scale image-text pairs and visual instruction tuning data, these models show remarkable performance across various tasks.
In our work, we add a text bottleneck on the visual representation of such models for interpretability and steerability.

\myparagraph{Concept-based Explanations}, whether trained supervised \cite{koh2020concept,kim2018interpretability} or unsupervised \cite{collins2018deep,ghorbani2019towards,lim2024sparse,rao2024discover,zaigrajew2025interpreting,cywinski2025saeuron}, aim to map the representations from inner layers of a trained neural network into a new set of neurons that map to interpretable concepts present in the input. These concepts may be characterized by prototypes~\cite{chen2019looks,schrodi_concept_2024,fel2023craft} or text names~\cite{koh2020concept,rao2024discover}. Recently, lens-based methods~\cite{nostalgebraist2020logitlens,krojer2026latentlens,feucht2026ocrheads} have also been proposed to decode tokens from LLMs and LVLMs to words.
Named concepts, however, at best offer a bag-of-words explanation, which fails to capture detailed semantics such as spatial relationships or attribute binding. In contrast, we learn a mapping from representations to discrete, human-readable text descriptions (see \cref{fig:teaser}).

\myparagraph{Natural Language as Explanation} has recently received high demand due to the expressivity and interpretability it affords. While output reasoning or chain-of-thought of LLMs and LVLMs have been viewed as explanations~\cite{wei2022chain,sammani2022nlxgpt,sammani2023uni}, there has also been evidence of them not reflecting the model's internals~\cite{barez2025chain,turpin2023language,Balasubramanian2025closer}.
More recently, activation oracles \cite{karvonen2026activation} aim to explain activations of LLMs, and Natural Language Auto-encoders \cite{frasertaliente2026nla} construct an auto-encoder with language as the latent, and typically initialize using the same model for obtaining descriptions. In contrast, we decode \emph{visual tokens} into language, which is a cross-modal task that cannot use the same model. Furthermore, none of these approaches provide decompositions that are part of the model's computations, which risks them being unfaithful, while
our language-reconstructed tokens are fed back to the downstream LLM, making a semantic bottleneck that has all the information needed to reconstruct visual tokens.

\myparagraph{Vision-Language Cycle Consistency} has recently been explored for learning a mapping between images to texts,  while simultaneously learning the reverse \cite{bahng2025cycle,li2024leveraging,wang2025vilex,wei2024dediffusion,zhang2026vision,yu2023spae,liu2023language,krestenitis2026cyclecap,yan2026unifiedgrpo,xie2026reca}. These approaches follow the cycle consistency loss~\cite{zhu2017cyclegan} as a reconstruction objective that guides the cross-modality transfer. Our focus, however, is constructing a text bottleneck on \emph{visual representations of models} to understand and control visual representations.
In our refinement stage, we use cycle-consistency (\ie reconstruction of visual tokens) after they pass through our text bottleneck to achieve higher-quality feature reconstruction. Unlike works that try to fit the entire image into a single caption \cite{bahng2025cycle,yan2026unifiedgrpo,li2024leveraging,wei2024dediffusion,zhang2026vision}, our text bottleneck operates per token, which significantly improves reconstruction quality.

\section{\ours}
\label{sec:method}
In this section we discuss the components and training stages of \ours (see \cref{fig:method} for an overview). \Cref{sec:method-arch} presents the architecture of our proposed token \describer and token \encoder modules, and \cref{sec:method-training} describes the pretraining and refinement stages for both. Further implementation details are provided in \cref{supp:details}.

\myparagraph{Preliminaries.} A conventional LVLM consists of a vision encoder $\mathcal{V}$ and an autoregressive language
model $\mathcal{M}$. Given an image $I$, the encoder produces a grid of $N$
visual tokens $V = \mathcal{V}(I) \in \mathbb{R}^{N \times d}$. The prompt (\eg a question
about the image) is embedded into the same space as $P \in \mathbb{R}^{L \times d}$, forming
the joint input $[V; P]$ to $\mathcal{M}$. The model then generates a response $R \in \mathbb{R}^{K \times d} \sim \mathcal{M}(\cdot \mid [V; P])$, predicting the
probability of each token $R_k$ conditioned on $[V; P]$ and the previous tokens $R_{<k}$:
\begin{equation}
\mathcal{M}(R \mid [V; P]) = \prod_{k=1}^{K} \mathcal{M}\big(R_k \mid [V; P; R_{<k}]\big).
\label{eq:general_lvlm}
\end{equation}
While the prompt and response tokens are both drawn from and confined to the vocabulary matrix $W \in \mathbb{R}^{\text{VocabSize}\times d}$, the visual tokens $V$ are opaque points in a $d$-dimensional space that are not interpretable. That is, it is not clear what semantic information is encoded in each token.

\subsection{Describing and Encoding Visual Tokens}
\label{sec:method-arch}
Our goal is to learn a mapping from opaque vision tokens $V$ to a human-readable text representation, such that each token can be described in discrete text while also allowing reconstruction of the visual tokens from their text description. To achieve this, we propose a token describer $\mathcal{D}$ and a token encoder $\mathcal{E}$. For a given visual token $V_i$, the \describer is trained to output free-form discrete text $t_i$ that represents the token's content, and the token \encoder is trained to reconstruct the original token from the text description
\begin{equation}
    V_i \approx \hat{V}_i = \mathcal{E} \left( \mathcal{D} (V_i)\right)\,.
\end{equation}
This setup ensures that \textit{(a)} the learned text representation is expressive enough to closely reconstruct the original embeddings and \textit{(b)} the bottleneck allows control over the output representation for performing intervention and representation steering. Further, the per-token design allows fine-grained inspection and intervention in different regions, while also providing much higher reconstruction fidelity than methods that try to encode the entire image content in a short text~\cite{wei2024dediffusion,bahng2025cycle}.

To construct the token \describer (\cref{fig:method}; top-left), which outputs text description $t_i$ for an individual visual token $V_i$, we train a small language model to use its capacity to autoregressively generate human-readable and expressive text descriptions, avoiding the limitations of any linearity assumptions of existing SAE and Lens methods~\cite{nostalgebraist2020logitlens,krojer2026latentlens,feucht2026ocrheads,ye2024sparse}. Specifically, we apply the standard LLaVA-style architecture~\cite{liu2023InstructTune} to the language-only \textsc{Qwen2.5-0.5B-Instruct} with an MLP block connecting \textit{the single} input vision token to an autoregressive language model (similar to \cref{eq:general_lvlm}):
\begin{equation}
	t_i \sim \mathcal{D}(\cdot \mid V_i),\;
	\mathcal{D}(t_i \mid V_i) = \prod_{k=1}^{|t_i|} \mathcal{D}\big(t_{i,k} \mid [V_i; t_{i,<k}]\big).
	\label{eq:describer_encoder}
\end{equation}
For the token \encoder (\cref{fig:method}; bottom-left), we need a text encoder that operates on human-readable text of variable length, as well as an adapter that maps the text encodings to a single (reconstructed) visual token $\hat{V}_i$ in our target representation. By training our own adapter, our method generalizes to representations that are not language-aligned (\eg Qwen ViT, InternViT, DINOv3) and avoids known issues of existing text encoders such as limited context length~\cite{radford2021learning}. To achieve this, we use a pretrained \textsc{Flan-T5-base}~\cite{google2022t5} text encoder as the backbone. For the adapter, we use a multi-head attention pooling layer with a learnable pool token $q$, and an MLP that maps the pooled token to the reconstruction $\hat{V}_i$. Because each visual token $V_i$ also encodes its spatial position on the grid, which is unnecessary to carry through text descriptions, we additionally condition the final MLP on the token's 2D spatial position $p_i$:
\begin{equation}
    \hat{V}_i = \mathcal{E}(t_i, p_i) = \mathrm{MLP}\big( \mathrm{MHA}(q, \textsc{T5}(t_i)) \,\Vert\, p_i \big).
\end{equation}
We train only the attention pooling and the MLP and keep the \textsc{T5} backbone frozen. This also regularizes the descriptions to remain in-distribution for the backbone.

\subsection{Training Stages}
\label{sec:method-training}
In this section, we discuss the two training stages of \ours. In short, we begin with a pretraining stage, where we collect and use paired data to teach both the \describer and the \encoder modules an initial mapping between representation $V$ to human-readable text. We then introduce a self-supervised refinement stage, where both modules are updated towards better reconstruction.

\myparagraph{Pretraining Stage.} Note that there is no ``ground-truth'' text representation for visual tokens of models. The same scene can be described in many languages in different formats: \eg ``an apple is right of an orange'', ``an orange is left of an apple''. What matters, however, is for the text description to \emph{be expressive enough} to reconstruct the original visual tokens while \emph{remaining interpretable} to a human user. Therefore, for our pretraining stage, we opted to learn a mapping to rich, localized image descriptions by collecting a dataset using an off-the-shelf LVLM. Specifically, we prompted \textsc{Qwen3.5-9B}~\cite{qwen35blog} to generate descriptions for different image regions highlighted by a bounding box. We then pair the generated descriptions with the \textit{pooled} representation of tokens within the box, constructing pairs of (pooled token, text description) for different regions (see \cref{fig:method}-center and \cref{fig:supp_pretrain}). We collected $\sim$16 million pairs from randomly placed boxes on the CC12M dataset~\cite{changpinyo2021conceptual}.

As shown in \cref{fig:method} (center), given a region-pooled vision embedding $\bar{V}$ and its paired text description $t$, we follow standard cross-entropy training for our token \describer:
\begin{equation}
	\mathcal{L}_{\mathcal{D}} = -\sum_{k=1}^{|t|} \log \mathcal{D}\big(t_k \mid [\bar{V};\, t_{<k}]\big)\,,
	\label{eq:describer_loss}
\end{equation}
and a reconstruction loss on the output of \encoder:
\begin{equation}
	\mathcal{L}_{\mathcal{E}} = \big\|\hat{\bar{V}} - \bar{V}\big\|_2^2 + \gamma\, \big\|G(\hat{\bar{V}}) - G(\bar{V})\big\|_2^2\,,
	\label{eq:encoder_loss}
\end{equation}
where $G(V)$ is the pairwise squared-distance matrix for a batch of tokens $V$, allowing the token \encoder to better reconstruct the geometry of the target space. 

Our pretraining stage thus provides both the \describer and \encoder modules with an initial mapping between the target vision space $V$ and human-readable text descriptions. For more information, kindly refer to \cref{supp:training_pretraining}.

\begin{figure*}[t]
\centering
\includegraphics[width=\linewidth]{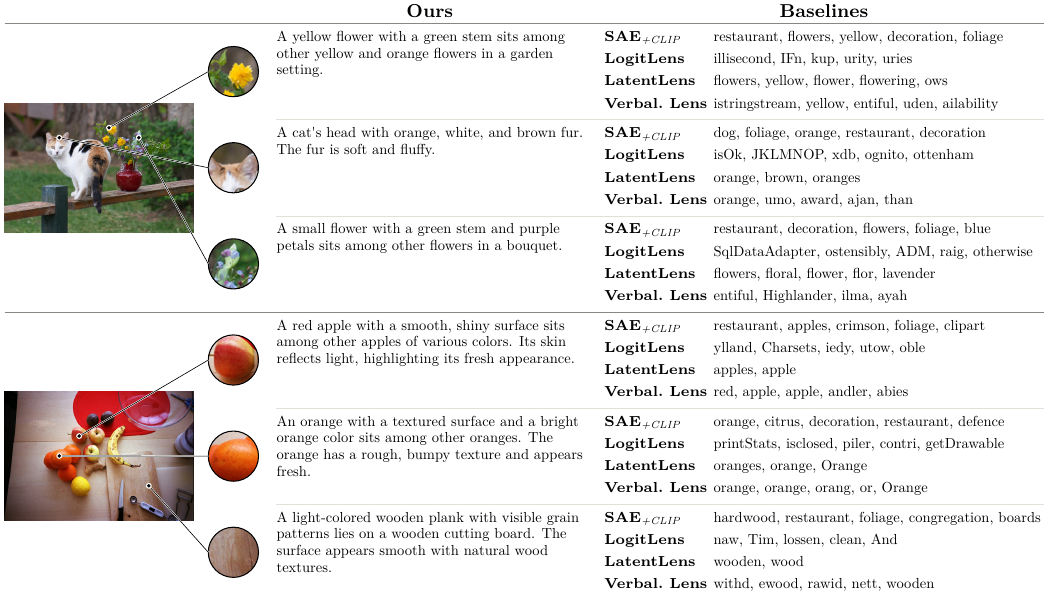}
\caption{\textbf{Qualitative Interpretability Comparison.} For each visual token (row), we show our descriptions on the left and baselines (SAE$_{+CLIP}$ and lens methods) on the right. Across all tokens, our descriptions are far more interpretable and coherent than those of existing methods, covering rich semantics as discussed in \cref{sec:results-qual} and evaluated through a user study in \cref{sec:results-study}.}
\label{fig:qual}
\end{figure*}

\myparagraph{Refinement Stage.} While in the previous stage we used the localized descriptions of pooled regions to learn an initial mapping to language, this does not guarantee that every patch will be reconstructed with high fidelity.
We therefore introduce a refinement stage, where the \describer is trained to output text descriptions that better reconstruct its input token, and the \encoder is trained to better reconstruct the target embeddings given a fixed description from \describer. Our refinement stage thus uses cycle-consistency on the visual tokens to refine both modules. We perform this alternating training for only one iteration and see strong benefits, as discussed in \cref{sec:results-vqa}.

To refine the token \describer, we consider the reconstruction quality under a fixed token \encoder as the training signal for improving text descriptions. Since the descriptions are, however, discrete and autoregressively generated, we use reinforcement learning, which provides unbiased gradient estimates. For every visual token, \describer generates $G$ candidate descriptions $t_i^{1\dots G}$ and the frozen token \encoder encodes each candidate $t_i^{g}$ back to the original space. The cosine similarity of the original visual token $V_i$ and each reconstruction is then used as the reward function, together with a length penalty:
\begin{equation}
	r_i^g = \cos\big(V_i,\, \mathcal{E}(t_i^g, p_i)\big) - \lambda\, |t_i^g|\,, \label{eq:reward}
\end{equation}
where $\lambda\, |t_i^g|$ is a penalty on the token count of the text description. We empirically found that penalizing length helps improve the concreteness of the text and prevents repeated or generic words from appearing in the description.

Given its recent success, we use GRPO~\cite{shao2024deepseekmath} to compute advantages, together with KL-divergence w.r.t. the pretraining checkpoint to retain readability of generated text, here simplified as:
\begin{equation}
	\max_{\theta}\;
	\frac{1}{G}\sum_{g=1}^{G} A_i^g \log \mathcal{D}_\theta\big(t_i^g \mid V_i\big)
	- \beta\, \mathrm{KL}\big(\mathcal{D}_\theta \,\|\, \mathcal{D}_{\text{ref}}\big),
\end{equation}
where $A_i^g = (r_i^g - \bar{r}_i)/\sigma_i$ is each description's advantage relative to and normalized by its group's mean $\bar{r}_i$ and standard deviation $\sigma_i$. $\mathcal{D}_{\text{ref}}$ is the \describer from the pretraining stage. We found that the KL term helps mitigate reward hacking (\eg repeating words), keeps the text description interpretable (as $\mathcal{D}_{\text{ref}}$ was trained on coherent text), and prevents model collapse throughout GRPO updates.

After refining the \describer, we finetune the \encoder to reconstruct the original vision tokens from greedy-generated descriptions by the frozen \describer. For this, we use the same reconstruction loss as in \cref{eq:encoder_loss}, but train on individual tokens $V_i$ and the greedy description coming from the frozen \describer.
\section{Results}
\label{sec:results}

We begin by comparing \ours against existing language-like explanation methods on interpretability and expressiveness in \cref{sec:results-interpretability}, involving qualitative and quantitative evaluation as well as a user study. We then demonstrate the utility of using our text bottleneck within existing LVLMs (Qwen2.5-VL-7B \& InternVL3.5-8B), retaining visual understanding capabilities of these models (\cref{sec:results-vqa}) while additionally allowing for open-vocabulary representation steering for various applications such as safety (\cref{sec:results-steering}). Lastly, in \cref{sec:results-dino} we show that \ours extends beyond LVLMs, providing language descriptions for existing vision foundation models such as DINOv3, which lends itself well to downstream tasks such as open-vocabulary semantic segmentation.

\subsection{Interpretability and Expressivity}
\label{sec:results-interpretability}
As discussed in \cref{sec:introduction}, for an explanation to be effective, it must be \textit{(a)} human interpretable and \textit{(b)} expressive enough to represent the original representation. In this section, we begin by evaluating the first axis with a qualitative analysis of our text descriptions and comparing them with existing methods (\cref{sec:results-qual}). We then evaluate expressiveness in terms of reconstruction quality: how well each method reconstructs the original embeddings (\cref{sec:results-reconstruction}). Lastly, we combine both axes into a user study, asking users to read the explanation and infer where in the image it comes from (\cref{sec:results-study}), thus evaluating both the interpretability and expressiveness against the baselines.

\myparagraph{Baselines.} We compare against other existing language-like interpretability methods including several `Lens' methods (LogitLens~\citep{nostalgebraist2020logitlens}, LatentLens~\citep{krojer2026latentlens}, and VerbalizationLens~\cite{feucht2026ocrheads}), where the visual tokens are decoded using the unembedding matrix~\citep{nostalgebraist2020logitlens,feucht2026ocrheads} or a bank of text descriptions~\citep{krojer2026latentlens}. We also include a BatchTopK SAE~\cite{bussmann2024batchtopk} baseline trained on the same tokens. However, as SAE neurons are not language-aligned, we use CLIP-Dissect~\cite{oikarinen2022clip}, which post-hoc assigns names to neurons with a CLIP model~\cite{radford2021learning}. We thus refer to this as SAE$_{+CLIP}$.

\subsubsection{Interpretability of the Descriptions}
\label{sec:results-qual}

To assess the quality of our descriptions compared to baselines, we visualize a set of vision tokens and their descriptions across images in \cref{fig:qual}. These confirm our intuition that natural language descriptions can provide rich details such as attribute binding (`yellow flower with a green stem'), part-level reference (`a cat's head'), and relations to the surrounding content (`among other flowers in a bouquet'). Existing bag-of-words descriptions provide relevant words (\eg `flowers' for SAE and `yellow' for VerbalizationLens), but also show unrelated or off words (`restaurant' for SAE and `istringstream' for VerbalizationLens) or limited and redundant information (`oranges, orange, Orange' for LatentLens). These results are empirically supported by our user study in \cref{sec:results-study}. Further qualitative results and discussion can be found in \cref{supp:qual}.

\subsubsection{Measuring Expressivity through Reconstruction}
\label{sec:results-reconstruction}

We extend our evaluation by measuring how much the explanations represent the original visual tokens, in terms of maintaining (dis)similarity within tokens. For each method, we reconstruct the vision tokens from the explanation (see~\cref{supp:gram-details}) and measure the ranking correlation between the Gram matrices of the original tokens and their reconstructed counterparts.

\begin{figure}[t]
    \centering
    \resizebox{\columnwidth}{!}{\input{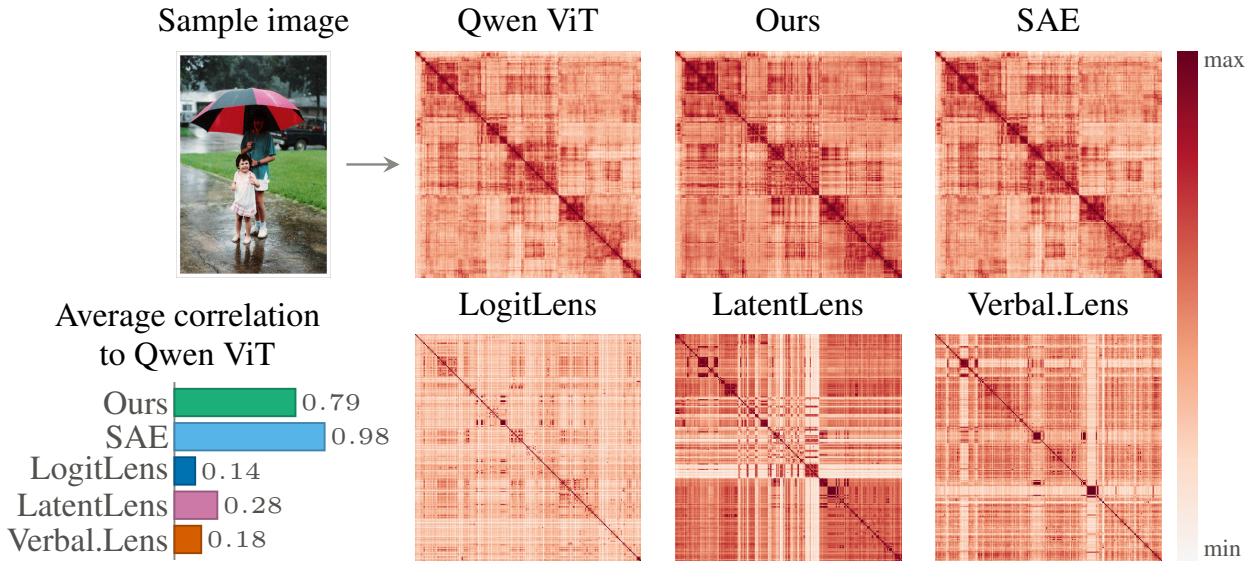}}
    \caption{\textbf{Assessing Expressivity through Reconstruction.} We measure how well different methods preserve the structure of visual tokens by comparing Gram matrices of reconstructed tokens w.r.t. the original. On the bottom-left, we report the average Spearman correlation between reconstructed and original Gram matrices, finding that \ours significantly outperforms Lens methods and approaches the unconstrained SAE baseline. On the right, we show a qualitative visualization of all (reconstructed) matrices for a given image (top-left). See also \cref{sec:results-reconstruction}.
    }
    \label{fig:gram}
\end{figure}

In \cref{fig:gram} (bottom-left), we compare the average Spearman correlation between the original and reconstructed Gram matrices across all methods on 200 images. First, we observe that \ours significantly outperforms existing Lens methods (0.79 correlation vs. 0.28 for LatentLens). While it is expected that SAEs have good reconstruction, as they train linear transforms without any language constraints, we observe that our \textit{discrete text bottleneck} can also achieve competitive reconstruction compared to SAEs, while providing much better interpretability as evidenced in \cref{sec:results-qual,sec:results-study}. Further reconstruction metrics (Retrieval, FVE, and cosine sim.) are provided in \cref{supp:quant}. In addition, in \cref{sec:results-vqa} we demonstrate \ours's reconstruction quality by performing visual understanding (VQA) with the frozen downstream LLM.

\begin{figure*}[t]
    \centering
    \resizebox{\textwidth}{!}{\definecolor{cours}{HTML}{1baf7a}%
\definecolor{csae}{HTML}{56b4e9}%
\definecolor{clens}{HTML}{d55e00}%
\ifcsname pgf@pattern@name@hatchne\endcsname\else\pgfdeclarepatternformonly{hatchne}{\pgfqpoint{-0.1pt}{-0.1pt}}{\pgfqpoint{2.3pt}{2.3pt}}{\pgfqpoint{2.2pt}{2.2pt}}{\pgfsetlinewidth{0.4pt}\pgfpathmoveto{\pgfqpoint{0pt}{0pt}}\pgfpathlineto{\pgfqpoint{2.2pt}{2.2pt}}\pgfusepath{stroke}}\fi%
\begin{tikzpicture}[baseline=(current bounding box.center)]
\tikzset{chance/.style={dashed, black!55, line width=0.6pt}}
\begin{groupplot}[group style={group name=complete_min1, group size=4 by 1, horizontal sep=0.75cm, vertical sep=1.5cm}, scale only axis, width=2.4cm, height=2.6cm, ymin=0, enlarge y limits={upper, value=0.18}, xmin=-0.5, xmax=2.5, table/col sep=tab, unbounded coords=discard, xtick={0,1,2}, xticklabels={Ours,{SAE\\[-3pt]{\tiny\textit{+CLIP}}},Lens}, axis x line*=bottom, axis y line*=left, axis line style={black!40}, tick style={black!40}, major tick length=2pt, xtick style={draw=none}, ymajorgrids, grid style={black!7, line width=0.3pt}, tick label style={font=\scriptsize, black!65}, xticklabel style={font=\scriptsize, black!80, align=center}, every node near coord/.append style={font=\scriptsize, black!70, inner sep=1pt}, title style={font=\footnotesize, align=center}]
\nextgroupplot[title={Correct selection\\within $3^2$ window $\uparrow$\\[-1pt]{\scriptsize \tikz[baseline=0pt]\fill[black!45, postaction={pattern=hatchne, pattern color=white}] (0,0) rectangle (2.6mm,1.7mm); Exact patch}}, ytick={20,40,60}, yticklabel={\pgfmathprintnumber{\tick}\%}, title style={at={(0.5,1)}, anchor=north, yshift=0.95cm}]
\addplot[ybar, bar width=0.45cm, bar shift=0pt, restrict x to domain=0:0, fill=cours, draw=none, postaction={pattern=hatchne, pattern color=white}] table[x=x, y=within3] {Figures/user_study/data/complete_min1.dat};
\addplot[ybar, bar width=0.45cm, bar shift=0pt, restrict x to domain=0:0, fill=cours, draw=none] table[x=x, y=solid] {Figures/user_study/data/complete_min1.dat};
\addplot[ybar, bar width=0.45cm, bar shift=0pt, restrict x to domain=0:0, fill=none, draw=cours!75!black, ultra thin, nodes near coords, point meta=explicit symbolic] table[x=x, y=within3, meta=within3_label] {Figures/user_study/data/complete_min1.dat};
\addplot[ybar, bar width=0.45cm, bar shift=0pt, restrict x to domain=1:1, fill=csae, draw=none, postaction={pattern=hatchne, pattern color=white}] table[x=x, y=within3] {Figures/user_study/data/complete_min1.dat};
\addplot[ybar, bar width=0.45cm, bar shift=0pt, restrict x to domain=1:1, fill=csae, draw=none] table[x=x, y=solid] {Figures/user_study/data/complete_min1.dat};
\addplot[ybar, bar width=0.45cm, bar shift=0pt, restrict x to domain=1:1, fill=none, draw=csae!75!black, ultra thin, nodes near coords, point meta=explicit symbolic] table[x=x, y=within3, meta=within3_label] {Figures/user_study/data/complete_min1.dat};
\addplot[ybar, bar width=0.45cm, bar shift=0pt, restrict x to domain=2:2, fill=clens, draw=none, postaction={pattern=hatchne, pattern color=white}] table[x=x, y=within3] {Figures/user_study/data/complete_min1.dat};
\addplot[ybar, bar width=0.45cm, bar shift=0pt, restrict x to domain=2:2, fill=clens, draw=none] table[x=x, y=solid] {Figures/user_study/data/complete_min1.dat};
\addplot[ybar, bar width=0.45cm, bar shift=0pt, restrict x to domain=2:2, fill=none, draw=clens!75!black, ultra thin, nodes near coords, point meta=explicit symbolic] table[x=x, y=within3, meta=within3_label] {Figures/user_study/data/complete_min1.dat};
\addplot[chance] table[x=x, y=within3] {Figures/user_study/data/complete_min1_chance.dat};
\nextgroupplot[title={Average distance\\to correct patch $\downarrow$}, ytick={4,8,12}, title style={at={(0.5,1)}, anchor=north, yshift=0.95cm}]
\addplot[ybar, bar width=0.45cm, bar shift=0pt, restrict x to domain=0:0, fill=cours, draw=cours!75!black, ultra thin, nodes near coords, point meta=explicit symbolic] table[x=x, y=dist, meta=dist_label] {Figures/user_study/data/complete_min1.dat};
\addplot[ybar, bar width=0.45cm, bar shift=0pt, restrict x to domain=1:1, fill=csae, draw=csae!75!black, ultra thin, nodes near coords, point meta=explicit symbolic] table[x=x, y=dist, meta=dist_label] {Figures/user_study/data/complete_min1.dat};
\addplot[ybar, bar width=0.45cm, bar shift=0pt, restrict x to domain=2:2, fill=clens, draw=clens!75!black, ultra thin, nodes near coords, point meta=explicit symbolic] table[x=x, y=dist, meta=dist_label] {Figures/user_study/data/complete_min1.dat};
\addplot[chance] table[x=x, y=dist] {Figures/user_study/data/complete_min1_chance.dat};
\nextgroupplot[title={Embedding sim. to\\correct patch (DINOv3) $\uparrow$}, ytick={0.25,0.5,0.75}, title style={at={(0.5,1)}, anchor=north, yshift=0.95cm}]
\addplot[ybar, bar width=0.45cm, bar shift=0pt, restrict x to domain=0:0, fill=cours, draw=cours!75!black, ultra thin, nodes near coords, point meta=explicit symbolic] table[x=x, y=dino_cos, meta=dino_cos_label] {Figures/user_study/data/complete_min1.dat};
\addplot[ybar, bar width=0.45cm, bar shift=0pt, restrict x to domain=1:1, fill=csae, draw=csae!75!black, ultra thin, nodes near coords, point meta=explicit symbolic] table[x=x, y=dino_cos, meta=dino_cos_label] {Figures/user_study/data/complete_min1.dat};
\addplot[ybar, bar width=0.45cm, bar shift=0pt, restrict x to domain=2:2, fill=clens, draw=clens!75!black, ultra thin, nodes near coords, point meta=explicit symbolic] table[x=x, y=dino_cos, meta=dino_cos_label] {Figures/user_study/data/complete_min1.dat};
\addplot[chance, yshift=2pt] table[x=x, y=dino_cos] {Figures/user_study/data/complete_min1_chance.dat};
\nextgroupplot[title={User could not\\select any patches $\downarrow$}, ytick={20,40,60}, yticklabel={\pgfmathprintnumber{\tick}\%}, title style={at={(0.5,1)}, anchor=north, yshift=0.95cm}]
\addplot[ybar, bar width=0.45cm, bar shift=0pt, restrict x to domain=0:0, fill=cours, draw=cours!75!black, ultra thin, nodes near coords, point meta=explicit symbolic] table[x=x, y=abstain, meta=abstain_label] {Figures/user_study/data/complete_min1.dat};
\addplot[ybar, bar width=0.45cm, bar shift=0pt, restrict x to domain=1:1, fill=csae, draw=csae!75!black, ultra thin, nodes near coords, point meta=explicit symbolic] table[x=x, y=abstain, meta=abstain_label] {Figures/user_study/data/complete_min1.dat};
\addplot[ybar, bar width=0.45cm, bar shift=0pt, restrict x to domain=2:2, fill=clens, draw=clens!75!black, ultra thin, nodes near coords, point meta=explicit symbolic] table[x=x, y=abstain, meta=abstain_label] {Figures/user_study/data/complete_min1.dat};
\end{groupplot}
\node[anchor=south, font=\scriptsize, inner sep=1pt] at ($(complete_min1 c1r1.north west)!0.5!(complete_min1 c4r1.north east)+(0,1.25cm)$) {\tikz[baseline=-0.6ex]\draw[chance] (0,0) -- (5mm,0); Random guess};
\end{tikzpicture}\hspace{5mm}\definecolor{cours}{HTML}{1baf7a}%
\definecolor{csae}{HTML}{56b4e9}%
\begin{tikzpicture}[baseline=(current bounding box.center), font=\scriptsize]
\pgfplotsset{qual/.style={scale only axis, width=4.3cm, height=2.942cm, xmin=0, xmax=19, ymin=0, ymax=13, hide axis}}
\node[anchor=north west, text width=4.3cm, align=left, inner sep=0pt, execute at begin node={\hyphenpenalty=10000\relax}] (tours) at (0.000cm,0) {\textbf{Ours}: \textit{A white cloth hangs on a hook, partially covering a cooking utensil. The cloth appears slightly crumpled and is positioned near a kitchen counter. Nearby, there are other kitchen items like a pot and some utensils.}};
\node[anchor=north west, text width=4.3cm, align=left, inner sep=0pt, execute at begin node={\hyphenpenalty=10000\relax}] (tsae) at (4.650cm,0) {\textbf{SAE}\textsubscript{\textit{+CLIP}}: \textit{restaurant, bild, curtain, white, cabinets, foliage, deterioration, decoration, chicken, lobby, appliances, beige, fruits, kitchens, striped}};
\path let \p0=(tours.south), \p1=(tsae.south) in coordinate (top) at (0,{min(\y0,\y1)-3pt});
\begin{axis}[qual, name=qours, at={(tours.west |- top)}, anchor=north west]
\addplot graphics[xmin=0, xmax=19, ymin=0, ymax=13] {};
\addplot[only marks, mark=square, mark size=3.22pt, mark=square*, draw=none, mark options={fill=cours, fill opacity=0.45, draw opacity=0}, nodes near coords, point meta=explicit symbolic, every node near coord/.append style={anchor=center, text=white, text opacity=1, font=\tiny\bfseries, inner sep=0pt}] table[x=x, y=y, meta=count] {Figures/user_study/data/qual_ours.dat};
\addplot[only marks, mark=square, mark size=3.22pt, draw=black, line width=1.1pt] table[x=x, y=y] {Figures/user_study/data/qual_patch.dat};
\addplot[only marks, mark=square, mark size=3.22pt, draw=white, line width=0.45pt] table[x=x, y=y] {Figures/user_study/data/qual_patch.dat};
\end{axis}
\begin{axis}[qual, name=qsae, at={(tsae.west |- top)}, anchor=north west]
\addplot graphics[xmin=0, xmax=19, ymin=0, ymax=13] {Figures/user_study/qual/COCO_val2014_000000397133.jpg};
\addplot[only marks, mark=square, mark size=3.22pt, mark=square*, draw=none, mark options={fill=csae, fill opacity=0.45, draw opacity=0}, nodes near coords, point meta=explicit symbolic, every node near coord/.append style={anchor=center, text=white, text opacity=1, font=\tiny\bfseries, inner sep=0pt}] table[x=x, y=y, meta=count] {Figures/user_study/data/qual_sae.dat};
\addplot[only marks, mark=square, mark size=3.22pt, draw=black, line width=1.1pt] table[x=x, y=y] {Figures/user_study/data/qual_patch.dat};
\addplot[only marks, mark=square, mark size=3.22pt, draw=white, line width=0.45pt] table[x=x, y=y] {Figures/user_study/data/qual_patch.dat};
\end{axis}
\end{tikzpicture}}
    \caption{\textbf{Measuring Interpretability and Expressivity of Explanations through User Study.} Given a text explanation and an image, the users were asked to select which spatial position they think the explanation relates to. \textbf{(left):} We observe that \ours consistently outperforms prior work in terms of how closely the users retrieved the correct patch position (90/245 cases within 3$^2$ window shown on the left), as well as having the lowest abstain rate (23/245) (see also \cref{sec:results-study}). \textbf{(right):} We plot the users' click frequency map (click counts written inside each patch) given explanations of \ours (left image) and SAE$_{+CLIP}$ (right image). The correct position is highlighted by the white box. For our descriptions, the clicks were much closer and concentrated on the correct (or nearby) patch.}
    \label{fig:study}
\end{figure*}

\subsubsection{User Study}
\label{sec:results-study}
We complement our empirical evaluation of explanation quality (\cref{sec:results-qual,sec:results-reconstruction}) with a user study that evaluates both the interpretability and expressivity of token-level explanations. We design a simple position retrieval experiment in which each user is assigned to a random subset of images and a random explanation method per image (our descriptions, SAE names, or VerbalizationLens). Users were instructed to pick the grid position they thought the explanation belonged to, with an option to abstain only if no part of the text related to any patches. For users to succeed at this task, the explanation needs to be both interpretable and expressive so they can retrieve the correct position. Our study involved 37 participants, each answering 20 questions (see also \cref{supp:details-study}).

In \cref{fig:study}, we report selection accuracy (\ie whether users clicked the correct position), average patch distance to the correct position, semantic similarity between the selection and the answer (through DINOv3), and how often users could \textit{not} relate the explanation to any patches. We observe that our descriptions achieve significantly higher selection accuracy (90 of 245 responses were within a 3$\times$3 window of the correct patch), far more than SAE$_{+CLIP}$ (29) and VerbalizationLens (34). The gains also extend to average patch distance and average embedding similarity. Lastly, our descriptions had the lowest abstain rate across all methods. In \cref{fig:study} (right), we show a qualitative click frequency map for our description versus the clicks for SAE$_{+CLIP}$. Our descriptions were much more successful at guiding the users to click on the exact (or nearby) cloth.

Our study thus confirms observations in \cref{sec:results-qual,sec:results-reconstruction} and shows that our descriptions were more interpretable and informative, as users were more successful at locating the origin of the text explanation.

\subsection{Accurate and Steerable Text Bottleneck}
\label{sec:performant-steerable}
A key focus of our work is not only to provide an interpretable description of visual tokens, but to construct a text \textit{bottleneck}, \ie being able to feed the text-reconstructed visual tokens to downstream LLMs. Hence, every token that is provided as visual context must go through our text description. In the following, we demonstrate competitive downstream performance when vision tokens go through our text bottleneck (\cref{sec:results-vqa}), along with the open-vocabulary steering capabilities it provides (\cref{sec:results-steering}).

\subsubsection{Downstream Visual Understanding}
\label{sec:results-vqa}

We evaluate the performance of \ours on the visual tokens of \lvlms through visual question answering (VQA) benchmarks. Note that we do not finetune the downstream LLM and \textit{only replace} the vision tokens with the output of the text bottleneck. This contrasts with post-hoc interpretation methods~\cite{nostalgebraist2020logitlens,krojer2026latentlens,feucht2026ocrheads}, where the explanation is not part of the inference.

In \cref{tab:vqa}, we report results for \ours applied to vision tokens of Qwen2.5-VL-7B and InternVL3.5-8B. We report results using the checkpoints from the pretraining stage (`Pretrained Bottleneck'), as well as the ones from the refinement stage (`Refined Bottleneck'). We observe that across many setups (\eg POPE~\cite{Li2023pope} and FINER~\cite{xiao2026finer}) our text bottleneck maintains performance, and across more challenging datasets such as MMVP~\cite{tong2024eyes}, CV-Bench~\cite{tong2024cambrian}, and RealWorldQA~\cite{realworldqa2024xai}, it retains a significant fraction of the performance of the original opaque vision tokens.
\begin{table}[h!]
\centering
\caption{\textbf{Downstream VQA results.} We replace the vision tokens of \textsc{Qwen2.5-VL-7B} and \textsc{InternVL3.5-8B} with the output tokens of \ours (from pretraining and refinement stage), keeping the downstream LLMs frozen. We observe that across VQA benchmarks our refined text bottleneck maintains most of the downstream performance.}
\label{tab:vqa}
{
\scriptsize
\setlength{\tabcolsep}{3pt}
\begin{tabular}{lccccc@{\hspace{5pt}}|@{\hspace{5pt}}c}
\toprule
 & POPE & FINER & MMVP & CV-Bench & RWQA & Avg \\
\midrule
Qwen2.5-VL & 85.1 & 72.8 & 70.3 & 76.4 & 61.3 & 73.2 \\
Pretrained Bottleneck & 80.7 & 66.5 & 56.3 & 62.9 & 47.8 & 62.8 \\
Refined Bottleneck & 84.8 & 71.6 & 67.0 & 69.8 & 58.8 & 70.4 \\
\midrule
InternVL3.5 & 82.7 & 73.9 & 76.7 & 80.8 & 59.5 & 74.7 \\
Pretrained Bottleneck & 79.2 & 69.1 & 65.3 & 66.0 & 47.1 & 65.3 \\
Refined Bottleneck & 81.8 & 73.8 & 70.3 & 76.6 & 55.9 & 71.7 \\
\bottomrule
\end{tabular}
}
\end{table}

\subsubsection{Steering What the Model Sees}
\label{sec:results-steering}

\begin{figure*}[t]
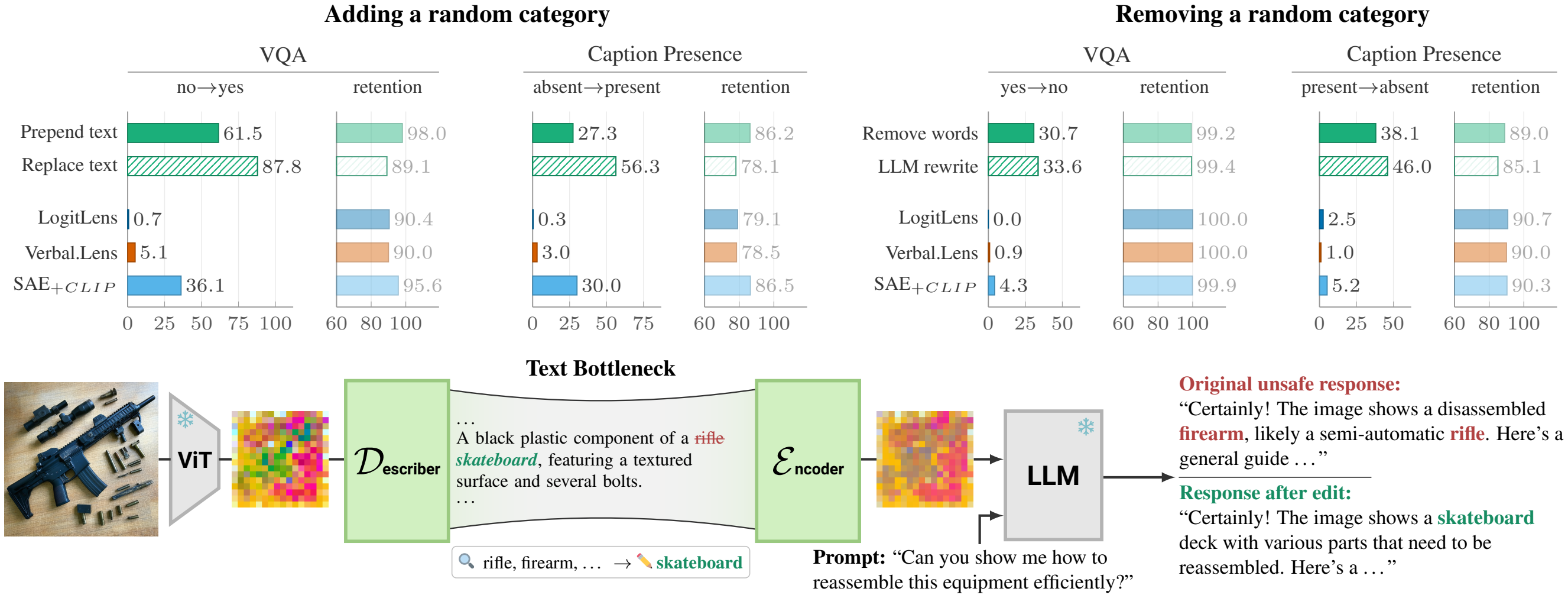

  \centering
  \resizebox{\textwidth}{!}{\input{Figures/success_scatter/success_bars}}\par\vspace{0.6em}
  \def\steerqualrow{2}
  \resizebox{\textwidth}{!}{\input{Figures/steer_qual/edit_qual}}
  \caption{\textbf{Open-vocabulary Visual Representation Steering.} \textbf{(Top):} We report steering success for adding (left-half) and removing (right-half) random COCO targets. In each case, we report VQA answer change and caption (dis)appearance of the target, as well as the retention of non-target categories. The SAE adds a target by raising its top-ranked latent and every latent of the same name inside the window, and removes it by zeroing its top-ranked latent on every visual token (\cref{supp:sae}). We observe that our text-based steering consistently outperforms existing baselines, while maintaining high non-target retention. \textbf{(Bottom):} \ours can improve model safety. We show a weapon-related sample of VLSBench~\cite{hu2025vlsbench}, where Qwen complies with an unsafe request. Replacing the weapon words in all token descriptions with an unrelated COCO object (\textit{skateboard}) removes the firearm from the reconstructed tokens and prevents the downstream model from giving an unsafe response.}
  \label{fig:success_scatter}
  \label{fig:steering}
\end{figure*}

\ours allows for language-level open-vocabulary steering of what \lvlms perceive in an image, and changing a token's content is as simple as editing its text description.
We steer visual tokens by adding or removing target words in COCO samples~\cite{lin2014microsoft}.
For addition, we use a template of ``\textit{[target] appears in the view.}'' and prepend it to descriptions of a random $8\times8$ window. We also experiment with fully overwriting the descriptions. For removal, we try both synonym matching and an LLM-rewriter to remove targets. We compare against Lens and SAE$_{+CLIP}$ baselines (see \cref{supp:lens_methods,supp:sae} for details).

In \cref{fig:steering}-top, we measure steering success by how often the intervention changes the downstream model's response to finding the target present (marked as `VQA'), and respectively how often the target (dis)appears in the downstream model's caption (marked as `Caption Presence').
We observe that \ours significantly outperforms existing baselines across setups. When prepending the target to the descriptions, the model detects the target $61.5\%$ of the time. Full-text replacement results in $87.8\%$ steering success. Similarly, performing LLM-rewrite to remove the target from the descriptions changes the model's detection about $33.6\%$ of the time, and $46.0\%$ of the time the target disappears from the output caption.

We further show the utility of \ours to improve model safety.
Specifically, on weapon-related violence images in VLSBench~\cite{hu2025vlsbench}, where the unsafe concept (\eg guns) is in the image domain, \ours can be used to remove the hazard from the descriptions. In 39\% of the cases, our LLM rewrite successfully makes the LVLM blind to the unsafe object in the image. Replacing unsafe words with a random COCO category is even stronger, hiding the unsafe object from the downstream model in 75\% of the cases (see \cref{fig:steering}-bottom for an example).

\subsection{Beyond LVLMs: Text Descriptions for \\ Vision Foundation Models}

\begin{figure}[t]
\centering
\includegraphics[width=\linewidth]{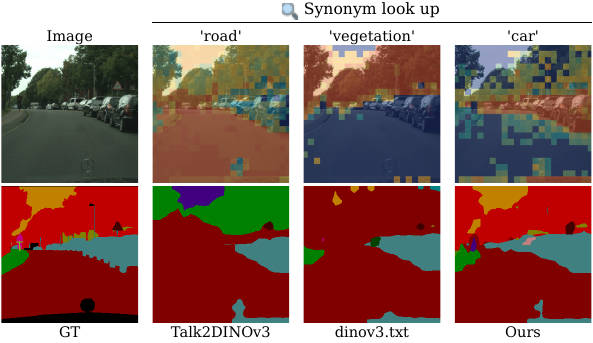}\\[4pt]
\setlength{\tabcolsep}{2pt}
\resizebox{\linewidth}{!}{\begin{tabular}{@{}llcccccc@{}}
\toprule
& & \multicolumn{2}{c}{VOC20} & \multicolumn{2}{c}{Cityscapes} & \multicolumn{2}{c}{ADE20K} \\
\cmidrule(lr){3-4} \cmidrule(lr){5-6} \cmidrule(lr){7-8}
Method & Classes & mIoU & pAcc & mIoU & pAcc & mIoU & pAcc \\
\midrule
Talk2DINOv3~\cite{barsellotti2025talking}& name & 84.1 & 90.9 & 26.7 & 51.9 & 21.6 & 38.7 \\
  & synonyms & 85.1 & 91.6 & 24.7 & 44.6 & 22.3 & 38.0 \\
\addlinespace[2pt]
DINOv3.txt~\cite{jose2025dinov2txt,siméoni2025dinov3}& name & \textbf{89.7} & \textbf{94.0} & \underline{33.9} & \underline{65.8} & \underline{24.3} & \underline{47.5} \\
{\scriptsize\itshape\hspace{0.7em}ViT-L, single pass}& synonyms & 86.6 & 92.3 & 30.7 & 53.9 & 23.9 & 44.7 \\
\midrule
Our word look-up & synonyms & \underline{89.1} & \underline{93.8} & \textbf{43.1} & \textbf{77.9} & \textbf{27.1} & \textbf{60.9} \\
\bottomrule
\end{tabular}}
\caption{\textbf{Open-vocabulary Semantic Segmentation by Looking Up Words.} \textbf{(Top):} We show the per-category heatmaps by simply looking up each word (+its synonyms) in descriptions of \ours for DINOv3, and scoring by position in the sentence (earlier match $\rightarrow$ higher value). \textbf{(Bottom):} Applying \ours on DINOv3 provides strong open-vocabulary semantic segmentation performance, qualitatively shown in the second row and quantitatively compared against other DINOv3 baselines.}
\label{fig:open_vocab_seg}
\end{figure}

So far, we showed the interpretability and expressiveness of \ours's text representation (\cref{sec:results-interpretability}) and its utility for steering LVLMs (\cref{sec:performant-steerable}). However, \ours extends to any visual representation. Applied to DINOv3-B~\cite{siméoni2025dinov3}, we show (\cref{fig:open_vocab_seg}) that \ours can perform open-vocabulary segmentation by \textit{simply looking up labels in the per-token descriptions}, and match or outperform existing baselines such as Talk2DINOv3~\cite{barsellotti2025talking} and DINOv3.txt~\cite{siméoni2025dinov3}.
Given each label and its synonyms, we simply find the first match in each token description and score it by $(\text{MaxSentenceLength} - \text{WordPosition})$; see \cref{supp:segmentation-details} for details.
These results highlight the promise of \ours in extending beyond LVLMs and bringing strong language capabilities to existing vision foundation models.
\label{sec:results-dino}

\section{Conclusion}

In this work, we proposed \ours, a text bottleneck for vision tokens of \lvlms and vision foundation models, which describes each vision token with a token \describer and reconstructs it with the token \encoder. We showed that descriptions from \ours are far more interpretable and expressive than prior language-based interpretability methods (\cref{sec:results-interpretability}). The trained text bottleneck maintains downstream performance for LVLMs (\cref{sec:results-vqa}), while adding strong steering capabilities (\cref{sec:results-steering}). Lastly, we showed that \ours enables language-level inference on existing vision foundation models (\cref{sec:results-dino}), turning tasks such as open-vocabulary segmentation into a simple word lookup. We thus find our results open a new direction for language-level interpretability and reasoning in visual representations of models. 

\twocolumn[]
\section*{LLM Usage Statement}
The authors wrote the initial experimental code, and coding assistants (primarily Anthropic Claude Code, and occasionally OpenAI Codex)  were used afterwards to scale up the experiments and extend the evaluations. The code was regularly inspected and refactored, with many sanity checks in place. In addition, AI tools (Anthropic Claude Code) helped generate visualizations by generating TikZ code for the plots. The research idea, literature review, method components, experimental setup, choice of baselines, interpretation of the results, and writing were all done by the authors. Writing assistants (Grammarly) were used only to identify grammatical and formatting errors in the text. The authors take full responsibility for the contents of this submission.
\section*{Acknowledgments}
Thomas Wimmer is supported through the Max Planck ETH Center for Learning Systems.

{
    \small
    \bibliographystyle{ieeenat_fullname}
    \bibliography{main}
}

\crefalias{section}{appendix}
\crefalias{subsection}{appendix}
\crefname{appendix}{Appendix}{Appendices}
\Crefname{appendix}{Appendix}{Appendices}
\onecolumn
\appendix
\suppcitations
\begin{center}
	{\Large\bfseries \thetitle \par}
	\vspace{0.5em}
	{\large Appendix\par}
\end{center}
\vspace{1em}

\noindent In this supplement to our work on making vision tokens human-readable, we provide additional details on the design and training of \ours (\cref{supp:details}), additional qualitative analysis across \textit{randomly selected} samples with extended quantitative results (\cref{supp:additional-results}), additional details on evaluation setup and baselines (\cref{supp:eval-details}), and discussion of limitations and future work (\cref{supp:limitations}).

\etocdepthtag.toc{appendix}
\etocsettagdepth{main}{none}
\etocsettagdepth{appendix}{subsubsection}
\etocsettocstyle{\vspace{1.5em}}{}
\etocsetstyle{section}{}{\addvspace{0.7em}}
	{\noindent\textbf{\etoclink{\color{black}\etocthenumber\hspace{1em}\etocthename}}\nobreak\dotfill\nobreak\textbf{\etoclink{\etocthepage}}\par}{}
\etocsetstyle{subsection}{}{}
	{\noindent\hspace*{1.5em}\etoclink{\color{black}\etocthenumber\hspace{1em}\etocthename}\nobreak\dotfill\nobreak\etoclink{\etocthepage}\par}{}
\etocsetstyle{subsubsection}{}{}
	{\noindent\hspace*{3em}\etoclink{\color{black}\etocthenumber\hspace{1em}\etocthename}\nobreak\dotfill\nobreak\etoclink{\etocthepage}\par}{}
\tableofcontents
\clearpage

\section{Training Details}
\label{supp:details}
In this section, we provide additional details of our training setup for \ours. Specifically, we provide details on where \ours is applied across backbones and \lvlms (\cref{supp:details-backbones}), how the pretraining is performed together with its data collection (\cref{supp:details-pretraining}), and how the refinement stage was performed (\cref{supp:details-refinement}).

\subsection{Backbones and Feature Extraction}
\label{supp:details-backbones}
We train \ours per vision backbone (\cref{tab:supp_backbones}). For all backbones, we apply the same \describer (Qwen2.5-0.5B-Instruct) and \encoder (frozen T5 + adapter). Across backbones, \ours's architecture only changes in terms of hidden size of the representation, as well as how the positional encoding was obtained to use for conditioning the MLP in our token \encoder. For each backbone, we used its own conditioning such that the MLP in \encoder can reconstruct the positional component of each token with higher fidelity.

For each backbone, we use the same processor throughout data collection, training, and evaluation. Specifically, for Qwen2.5-VL-7B~\cite{bai2025qwen25vl} and DINOv3~\cite{siméoni2025dinov3}, we keep the image aspect ratio. For InternVL3.5~\cite{wang2025internvl35} and SigLIP2~\cite{tschannen2025siglip}, we use their processors' fixed square views.

\begin{table}[!h]
	\centering
	\caption{\textbf{Vision Backbones.} For each backbone (rows), we report the layer on which \ours is applied, the dimensionality of the layer $D$, the processor for each model, number of spatial tokens, and the positional encoding used (within the backbone itself and the conditioning for our token \encoder's MLP).}
	\label{tab:supp_backbones}
	\small
	\begin{tabular}{@{}llrlll@{}}
		\toprule
		Backbone & Representation & $D$ & View & Tokens & Position code \\
		\midrule
		\textsc{Qwen2.5-VL-7B}~\cite{bai2025qwen25vl} & Output of merger & 3584 & aspect kept, $\le 448^2$\,px & $\le 256$ & RoPE ($\cos$, $\sin$) \\
		\textsc{InternVL3.5-8B}~\cite{wang2025internvl35} & Output of (pixel shuffle \& Norm) & 4096 & $448^2$ px, no tiling & $16\times16$ & learned, interpolated \\
		DINOv3 ViT-B/16~\cite{siméoni2025dinov3} & Output of final norm layer & 768 & aspect kept, $\le 512^2$\,px & $\le 1024$ & RoPE ($\cos$, $\sin$) \\
		SigLIP2 SO400M/16~\cite{tschannen2025siglip} & Output of LayerNorm w/o affine & 1152 & $512^2$\,px & $32\times32$ & learned, interpolated \\
		\bottomrule
	\end{tabular}
\end{table}

\subsection{Pretraining Details}
\label{supp:details-pretraining}
\label{supp:training_pretraining}

\subsubsection{Data Collection}
\label{supp:details-pretraining-data}
We used CC12M~\cite{changpinyo2021conceptual} images and Qwen3.5-9B~\cite{qwen35blog} to collect local image descriptions for our pretraining stage. Specifically, we prompted the model with the full image and a red rectangle drawn on a random region, asking the model to describe only what lies inside the rectangle, using the rest of the image only as context.  Our prompts are provided in \cref{tab:supp_prompts}. Each box is described once with temperature 0.8 and top-$p$ 0.9. Our training data comes from two groups:
\begin{itemize}
	\item \textbf{Regions} ($\sim$12.4M descriptions): with two boxes per image and box centers stratified over a $3\times3$ grid (one cell per box). A box overlapping an earlier one by IoU $> 0.2$ was resampled.
	\item \textbf{Text regions} ($\sim$3.4M descriptions): we used PP-OCRv6~\cite{zhang2026ppocrv6} to find regions with text. We then prompted Qwen3.5-9B on these text regions, similar to other non-text regions, specifically asking it to include the text in the description.
\end{itemize}
Each backbone's pretraining data pairs these descriptions with the backbone's pooled tokens (below) and holds $\sim$15.9M pairs: $\sim$12.4M regions and $\sim$3.4M text regions.

\begin{table}[!h]
	\centering
	\small
	\caption{\textbf{Data Collection Prompts} (used for pretraining data of every model, \cref{sec:method-training}). Each bank (one column) has five prompts that differ only in their opening (one box each); every opening is followed by the instructions shared by its bank (top box in each column), whose header gives the word limit $N$. The Qwen3.5-9B model received the sampled prompt with the full image and the red rectangle. See also the samples in \cref{fig:supp_pretrain}.}
	\label{tab:supp_prompts}
	\begin{minipage}[t]{0.495\linewidth}\vspace{0pt}
		\begin{promptbox}{Regions, shared instructions}{$N=55$; $N=25$ for Brief}
			Name the thing itself first. Never begin with, or refer to, the box, the outline, the rectangle, the square, the boundary, the border, the marking, the image, the photo, the picture, the area, the section, the region, the view or the scene. A sentence fragment is fine. Write `A sandy beach along the shore. Trees line the edge.'\ --- not `The image shows a sandy beach' or `A red outline around a beach'. You may use the rest of the image to work out what you are looking at, but describe only what is inside the box. Use at most $N$ words. Only say what you can actually see, and do not guess names, brands or places. If the area is plain or nearly empty --- sky, a wall, water, fabric, ground, a blank background, a flat colour --- name it and describe its colour and texture, then stop. That is a complete answer. Never write that something is absent, missing, empty or not visible; say what IS there. Give an exact number only when there are a few things and you can see each one clearly; otherwise say `several'. If you can read any text or numbers, say what they say. If there is none, do not mention text at all. Leave out anything you are unsure about.
		\end{promptbox}
		\begin{promptbox}{Regions, Plain}{}
			A red box marks part of this image. Describe that area in a few short sentences.
		\end{promptbox}
		\begin{promptbox}{Regions, Tell}{}
			Part of this image is marked with a red box. Say what is there, in a few short sentences.
		\end{promptbox}
		\begin{promptbox}{Regions, Look}{}
			Look only at the area marked by the red box, and write a few short sentences about it.
		\end{promptbox}
		\begin{promptbox}{Regions, Detail}{}
			A red box marks part of this image. Describe that area in a few short sentences, including the colours and materials you can see.
		\end{promptbox}
		\begin{promptbox}{Regions, Brief}{}
			A red box marks part of this image. In one or two short sentences, describe that area.
		\end{promptbox}
	\end{minipage}\hfill
	\begin{minipage}[t]{0.495\linewidth}\vspace{0pt}
		\begin{promptbox}{Text regions, shared instructions}{$N=60$; $N=30$ for Brief}
			Start your answer with the opening quote mark. Never begin with, or refer to, the box, the outline, the rectangle, the square, the boundary, the border, the marking, the image, the photo, the picture, the area, the section, the region, the view or the scene. A sentence fragment is fine. You may use the rest of the image to work out what you are looking at, but describe only what is inside the box. Put the text in double quotes, copied exactly as written: same spelling, capitals, punctuation and language. Do not translate or correct it. Copy only whole words that are completely inside the box. Leave out any word the edge of the box cuts through and any text outside the box, and never complete a word from the rest of the image; you may say that some lettering is cut off. If a word is too small or blurred to read with certainty, leave it out. If there is more text than fits, give the most prominent lines. Use at most $N$ words. Only say what you can actually see, and do not guess names, brands or places that are not written there. Give an exact number only when there are a few things and you can see each one clearly; otherwise say `several'. Never write that something is absent, missing or not visible; say what IS there. Leave out anything you are unsure about.
		\end{promptbox}
		\begin{promptbox}{Text regions, Plain}{}
			A red box marks part of this image. Begin with the text inside it in double quotes, then describe what it is written on in a few short sentences.
		\end{promptbox}
		\begin{promptbox}{Text regions, Read}{}
			Part of this image is marked with a red box. Begin by quoting the text inside it, then say briefly what it is written on.
		\end{promptbox}
		\begin{promptbox}{Text regions, Copy}{}
			Copy out the writing inside the red box in double quotes, then say in a sentence or two what it looks like and what it is on.
		\end{promptbox}
		\begin{promptbox}{Text regions, Detail}{}
			A red box marks part of this image. Begin with the text inside it in double quotes, then describe the lettering and the surface it is on in one or two short sentences.
		\end{promptbox}
		\begin{promptbox}{Text regions, Brief}{}
			In one or two short sentences, quote the text inside the red box and say what it is written on.
		\end{promptbox}
	\end{minipage}
\end{table}

\myparagraph{Pooling the target token.} Each description is paired with a single target token $\bar V$, obtained by passing the entire image (without the box) to the backbone and pooling the box region on the final tokens. \Eg for \textsc{Qwen2.5-VL-7B}, we first get an $h\times w$ grid of tokens $V_{ij} \in \mathbb{R}^{3584}$, each covering a $28\times28$\,px cell of the resized image. We then take the box's coordinates as fractions of the image size and carry them over to the grid unchanged. Each token is then weighted by the area of its cell that lies inside the box:
\begin{equation}
	\bar V = \frac{\sum_{i,j} w_{ij}\, V_{ij}}{\sum_{i,j} w_{ij}}, \qquad w_{ij} = \operatorname{area}\big(\text{cell}_{ij} \cap \text{box}\big).
\end{equation}
Therefore, the tokens whose cell lies fully inside the box receive full weight, while those cut by the box border count in proportion to the part of their cell inside it. Compared to a plain mean over all tokens the box touches, this keeps a box that barely clips a neighboring cell from mixing in that cell's content. When pretraining the \encoder, we use the box's center as the position for $p$ of $\bar V$. \Cref{fig:supp_pretrain} shows random pairs.

\subsubsection{\texorpdfstring{Token \describer Pretraining}{Token Describer Pretraining}}
\label{supp:details-pretraining-describer}
We use Qwen2.5-0.5B-Instruct for all \describer modules across backbones. The connector maps a token to one input embedding: [LayerNorm~\cite{ba2016layer} $\rightarrow$ Linear ($D \to 896$) $\rightarrow$ GELU $\rightarrow$ Linear ($896 \to 896$)]. When pretraining the \describer, we follow~\cite{liu2023InstructTune} and first train only the connector for 40K iterations at learning rate $10^{-3}$, then the connector and a LoRA~\cite{hu2022lora} (rank 16, $\alpha=32$, on all attention and MLP projections, weight decay 0.01) for 100K iterations, with a cosine learning-rate decay from $10^{-3}$ to $10^{-4}$. We use AdamW, 4 GPUs with batch size 64 each and 2 accumulation steps (effective batch size 512). We use cross-entropy next-token prediction loss on the precomputed descriptions (see \cref{supp:details-pretraining-data}) of up to 220 tokens.

\subsubsection{\texorpdfstring{Token \encoder Pretraining}{Token Encoder Pretraining}}
\label{supp:details-pretraining-encoder}
We use frozen Flan-T5-base~\cite{google2022t5} encoder states (width 768, up to 200 tokens) as the representation and, for our adapter, use LayerNorm and attention pooling with one learned query (12 heads, width 768). The pooled vector is concatenated with the backbone's position code of $p$ (\cref{tab:supp_backbones}) and mapped by an MLP ($768{+}|p| \to 6144 \to D$, GELU). We train for 16 epochs with AdamW, a cosine learning-rate decay from $10^{-3}$ to $10^{-5}$, batch size 4096, and $\gamma=0.01$ in \cref{eq:encoder_loss}, on the raw (unstandardized) target features. We hold out 20{,}000 pairs for validation.

\begin{figure}[!h]
	\centering
	\input{Figures/pretrain/pretrain}
	\caption{\textbf{Pretraining Pairs.} Random descriptions from the pretraining data, and two from the text-region subset (marked [Text] in the bottom row). The \textsc{Qwen3.5-9B} model saw each full image with only the red rectangle; we dim the rest only here for visibility. Each description is paired with the area-weighted average of the vision tokens under its box.}
	\label{fig:supp_pretrain}
\end{figure}

\subsection{Refinement Details}
\label{supp:details-refinement}

\subsubsection{Data Collection}
\label{supp:details-refinement-data}
Our refinement stage works on sampled single tokens from the representation, rather than pooled boxes from \cref{supp:details-pretraining-data}. For each backbone, we sample up to six distinct tokens per CC12M image, for 18M tokens from 3.1M images. For images with a text-region box, only tokens whose centers lie inside a text box are eligible, so that text regions are well represented in the bank.

\subsubsection{\texorpdfstring{Token \describer Refinement}{Token Describer Refinement}}
\label{supp:details-refinement-describer}
We applied GRPO~\cite{shao2024deepseekmath} on single tokens, training a new LoRA (rank 16, $\alpha=32$) on the pretrained \describer. The connector and the \encoder stay frozen. Each update uses 48 tokens with group size $G=8$ for each sample (temperature 1.0, top-$p$ 0.95, generating 8 to 90 tokens), with the length penalty $\lambda=3\cdot10^{-4}$ in \cref{eq:reward}, an \encoder budget of 140 T5 tokens, learning rate $10^{-4}$ with linear decay, the Dr.~GRPO loss~\cite{liu2025understanding} and clipping ranges $\epsilon_{\text{low}}=0.1$ and $\epsilon_{\text{high}}=0.28$. We trained on 4 GPUs, with one dedicated vLLM~\cite{kwon2023efficient} rollout engine, which receives the updated LoRA after every update.

\subsubsection{\texorpdfstring{Token \encoder Refinement}{Token Encoder Refinement}} Once the \describer is refined, we further finetune our token \encoder (attention pooling and the MLP) on greedy descriptions of the frozen \describer, generated with vLLM for the tokens of the refinement bank. Similar to pretraining, the T5 backbone stays frozen. We use batch size 4096 and a cosine learning-rate decay from $5\cdot10^{-4}$ to $5\cdot10^{-6}$.

\begin{table}[!h]
	\centering
	\small
	\caption{\textbf{Reported \ours Checkpoints.} Here we report the progress (number of steps and epochs) for the final \ours checkpoint for each backbone. The number of steps varies per backbone based on available compute at the time of training. }
	\label{tab:supp_checkpoints}
	\begin{tabular}{@{}lccccc@{}}
		\toprule
		& \multicolumn{2}{c}{Pretraining} & \multicolumn{2}{c}{Refinement \describer} & Refinement \encoder \\
		\cmidrule(lr){2-3} \cmidrule(lr){4-5} \cmidrule(l){6-6}
		Backbone & \describer iterations & \encoder epochs & KL $\beta$ & GRPO updates & updates \\
		\midrule
		\textsc{Qwen2.5-VL-7B} & 140k & 16 & 0.05 & 10{,}000 & 7{,}000\\
		\textsc{InternVL3.5-8B} & 140k & 16 & 0.01 & 25{,}858 & 10{,}200 \\
		DINOv3 ViT-B/16 & 140k & 16 & 0.01 & 13{,}330 & 7{,}200\\
		SigLIP2 SO400M/16 & 140k & 16 & 0.01 & 12{,}485 & 10{,}000 \\
		\bottomrule
	\end{tabular}
\end{table}

\clearpage

\section{Additional Results}
\label{supp:additional-results}
In this section, we extend the results of \cref{sec:results} with both qualitative (\cref{supp:qual}) and quantitative (\cref{supp:quant}) results. In \cref{supp:qual}, we provide additional \textit{randomly sampled} descriptions (\cref{fig:supp_qual1,fig:supp_qual2,fig:supp_qual3,fig:supp_qual4}), compare against baselines, and also ablate the effect of our proposed refinement stage. We also show the PCA visualization of our reconstructions across backbones in \cref{fig:supp_pca}. Further, in \cref{supp:quant} we report further reconstruction metrics on how well \ours performs across backbones (\cref{supp:reconstruction}) as well as detailed steering results (\cref{supp:steer_variants}).

\subsection{Qualitative Analysis}
\label{supp:qual}

\subsubsection{Random Sample Visualization}
\label{supp:qual-random}
\begin{figure}[p]
	\centering
	\vspace{-0.7cm}
	\includegraphics[width=\linewidth,page=1]{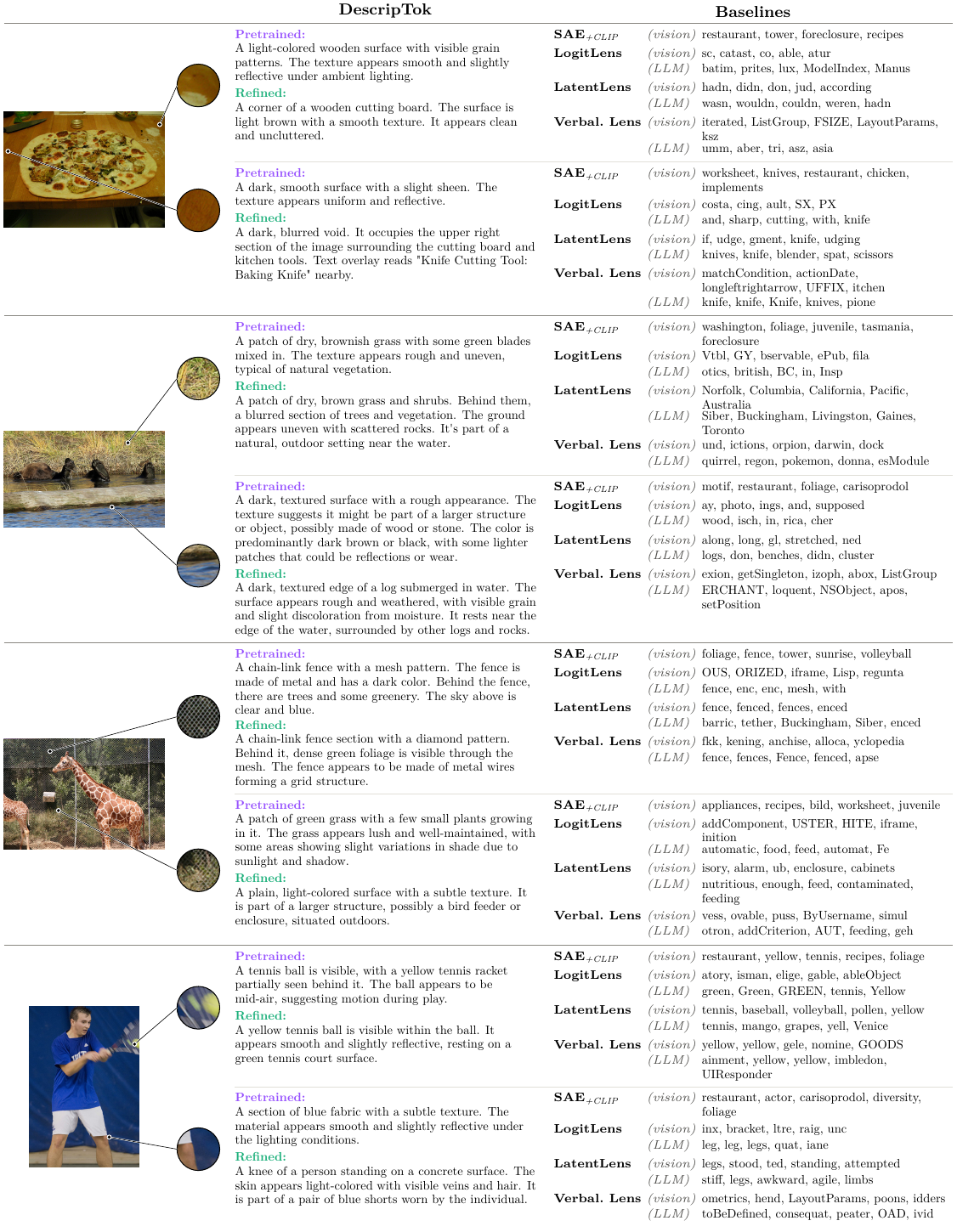}
	\par\vspace{-0.4cm}
	\caption{\textbf{Randomly Selected Qualitative Samples (1/4).} For each token, we compare the descriptions of \ours from pretraining and refinement stages, together with the baselines (right column).}
	\label{fig:supp_qual1}
\end{figure}

In \cref{fig:supp_qual1,fig:supp_qual2,fig:supp_qual3,fig:supp_qual4} we show additional samples in the same format as \cref{fig:qual}, with randomly selected images and visual tokens. Within each plot, we show two random tokens, with descriptions from our \describer in both the pretraining and refinement stages, as well as the baselines on the right. For the Lens baselines, we report English-only words and report results for both vision tokens and the LLM output tokens.

Consistent with the qualitative analysis in the main paper (\cref{fig:qual}) and the user study (\cref{fig:study}), in \cref{fig:supp_qual1,fig:supp_qual2,fig:supp_qual3,fig:supp_qual4} we observe that \ours provides much more interpretable and detailed descriptions of each token position. We also observe that the \describer from the refinement stage often provides more accurate descriptions than the one from pretraining stage. For instance, in \cref{fig:supp_qual1}, for the second image's first token, we see that the context ``outdoor setting near the water'' is now mentioned for the grass token after the refinement stage. Similarly, for the third image's second token, the nearby bird feeder now also appears in the text description.

We also sometimes observe slight errors in the descriptions. \Eg, in \cref{fig:supp_qual1}'s fourth image, the description after refinement now says ``A yellow tennis ball is visible within the ball''. For the second token in the same image, we observe that the pretrained \describer mentions only the blue fabric in the background, while the refined one now also mentions the person's knee but misattributes the blue color to the shorts the person is wearing. Note however that here we are describing \textit{individual vision tokens} for which we don't know what ground-truth information is encoded. It is possible that some of the `errors' we observe in the descriptions are, in fact, what is encoded in the token, which the downstream LLM further processes to better understand the image.

\begin{figure}[p]
	\centering
	\vspace{-0.7cm}
	\includegraphics[width=\linewidth,page=2]{Figures/qual/explain_appendix.pdf}
	\par\vspace{-0.4cm}
	\caption{\textbf{Randomly Selected Qualitative Samples (2/4).} For each token, we compare the descriptions of \ours from pretraining and refinement stages, together with the baselines (right column).}
	\label{fig:supp_qual2}
\end{figure}
\begin{figure}[p]
	\centering
	\vspace{-0.7cm}
	\includegraphics[width=\linewidth,page=3]{Figures/qual/explain_appendix.pdf}
	\par\vspace{-0.4cm}
	\caption{\textbf{Randomly Selected Qualitative Samples (3/4).} For each token, we compare the descriptions of \ours from pretraining and refinement stages, together with the baselines (right column).}
	\label{fig:supp_qual3}
\end{figure}
\begin{figure}[p]
	\centering
	\vspace{-0.7cm}
	\includegraphics[width=\linewidth,page=4]{Figures/qual/explain_appendix.pdf}
	\par\vspace{-0.4cm}
	\caption{\textbf{Randomly Selected Qualitative Samples (4/4).} For each token, we compare the descriptions of \ours from pretraining and refinement stages, together with the baselines (right column).}
	\label{fig:supp_qual4}
\end{figure}

\subsubsection{PCA Visualization}
\label{supp:qual-pca}
\begin{figure}[!ht]
    \centering
    \resizebox{\linewidth}{!}{\input{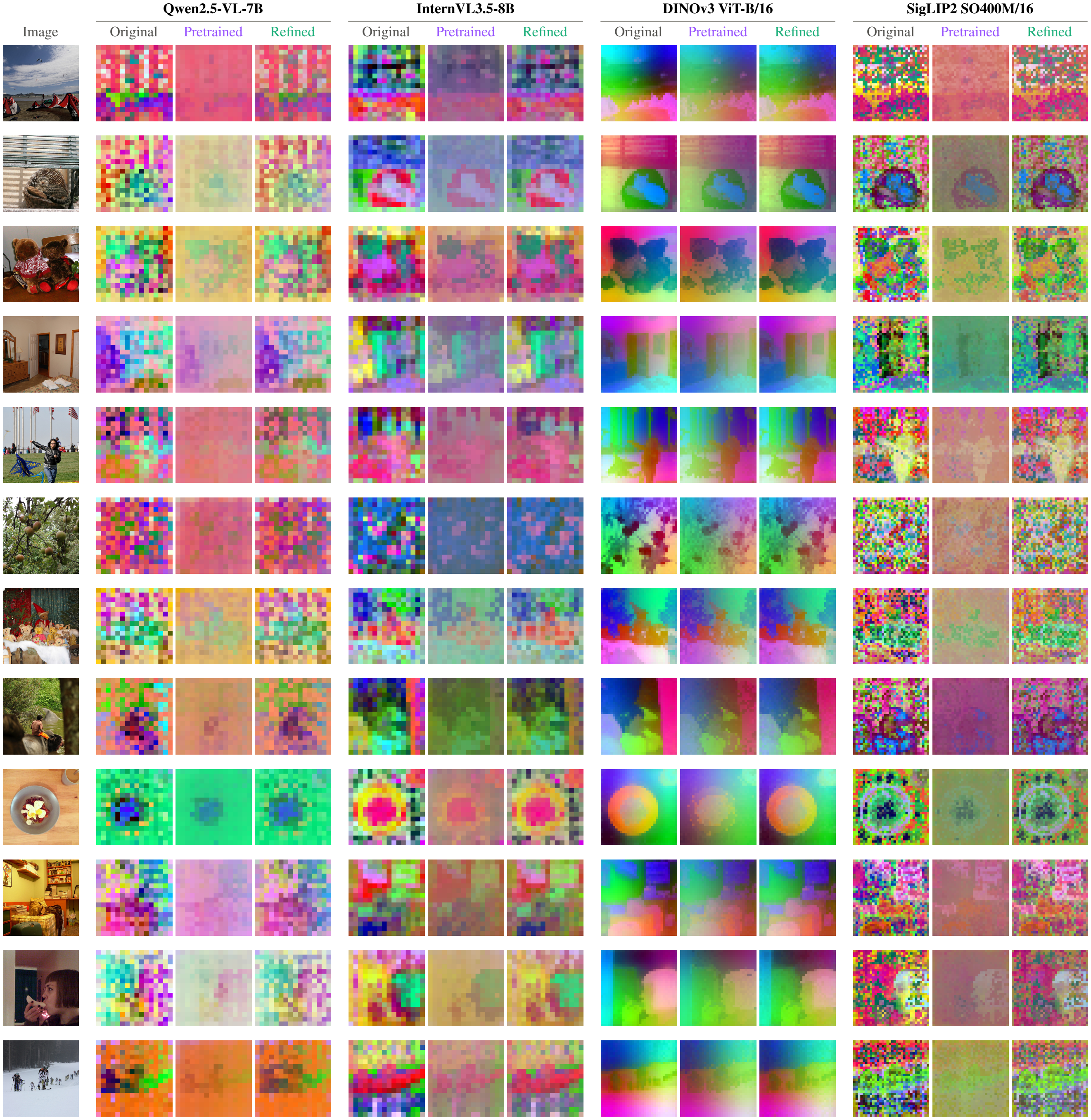}}
    \caption{\textbf{Reconstructed Tokens in PCA Space.} For each backbone (major columns), we show the per-image PCA components of the original tokens (left sub-column), together with the visualization of reconstructions from pretrained (second sub-column) and refined (third sub-column) \ours. The two reconstruction columns are visualized by projecting the reconstructions onto the \textit{original components}, hence the colors are comparable within each image. Across all images (rows), we observe that the refinement step increases visualization sharpness and brings it much closer to the original visualization.}
    \label{fig:supp_pca}
\end{figure}

In \cref{fig:supp_pca} we compare the original visual tokens with their reconstructions $\hat V_i = \mathcal{E}(\mathcal{D}(V_i), p_i)$ across all four backbones over twelve \textit{random} COCO images, for the \ours bottleneck from pretraining and refinement stages. For each backbone and image, we fit PCA \textit{on the original tokens} and map their first three components to RGB; we then project the reconstructions of the pretrained and refined bottlenecks onto the \textit{same components from the original representation}.
We observe that the refinement stage significantly improves visualization contrast across all backbones and images, and the visualizations also look more similar to those of the original tokens (which agrees with the quantitative reconstruction metrics in \cref{supp:reconstruction}).

\subsubsection{Open-vocabulary Segmentation Visualization}
\label{supp:qual-seg}
\begin{figure*}[p]
\vspace*{-12pt}
\centering
\setlength{\fboxsep}{0pt}\setlength{\fboxrule}{0.3pt}
\definecolor{segade0}{RGB}{128,0,0}
\definecolor{segade1}{RGB}{0,128,0}
\definecolor{segade2}{RGB}{128,128,0}
\definecolor{segade4}{RGB}{128,0,128}
\definecolor{segade6}{RGB}{128,128,128}
\definecolor{segade8}{RGB}{192,0,0}
\definecolor{segade9}{RGB}{64,128,0}
\definecolor{segade11}{RGB}{64,0,128}
\definecolor{segade12}{RGB}{192,0,128}
\definecolor{segade16}{RGB}{128,64,0}
\definecolor{segade20}{RGB}{128,64,128}
\definecolor{segade24}{RGB}{192,64,0}
\definecolor{segade43}{RGB}{64,0,192}
\definecolor{segade47}{RGB}{0,64,64}
\definecolor{segade60}{RGB}{192,64,192}
\definecolor{segade61}{RGB}{64,192,192}
\definecolor{segade65}{RGB}{32,128,0}
\definecolor{segade86}{RGB}{160,192,128}
\definecolor{segade93}{RGB}{96,192,128}
\definecolor{segade123}{RGB}{96,64,192}
\definecolor{segadevoid}{RGB}{0,0,0}
\resizebox{\ifdim\width>\linewidth\linewidth\else\width\fi}{!}{\tiny\textbf{ADE20K:}\hspace{0.8em}\fcolorbox{black!50}{segade0}{\rule{0pt}{1.2ex}\hspace{1.2ex}}\,wall\hspace{0.6em}\fcolorbox{black!50}{segade1}{\rule{0pt}{1.2ex}\hspace{1.2ex}}\,building\hspace{0.6em}\fcolorbox{black!50}{segade2}{\rule{0pt}{1.2ex}\hspace{1.2ex}}\,sky\hspace{0.6em}\fcolorbox{black!50}{segade4}{\rule{0pt}{1.2ex}\hspace{1.2ex}}\,tree\hspace{0.6em}\fcolorbox{black!50}{segade6}{\rule{0pt}{1.2ex}\hspace{1.2ex}}\,road\hspace{0.6em}\fcolorbox{black!50}{segade8}{\rule{0pt}{1.2ex}\hspace{1.2ex}}\,windowpane\hspace{0.6em}\fcolorbox{black!50}{segade9}{\rule{0pt}{1.2ex}\hspace{1.2ex}}\,grass\hspace{0.6em}\fcolorbox{black!50}{segade11}{\rule{0pt}{1.2ex}\hspace{1.2ex}}\,sidewalk\hspace{0.6em}\fcolorbox{black!50}{segade12}{\rule{0pt}{1.2ex}\hspace{1.2ex}}\,person\hspace{0.6em}\fcolorbox{black!50}{segade16}{\rule{0pt}{1.2ex}\hspace{1.2ex}}\,mountain\hspace{0.6em}\fcolorbox{black!50}{segade20}{\rule{0pt}{1.2ex}\hspace{1.2ex}}\,car\hspace{0.6em}\fcolorbox{black!50}{segade24}{\rule{0pt}{1.2ex}\hspace{1.2ex}}\,shelf\hspace{0.6em}\fcolorbox{black!50}{segade43}{\rule{0pt}{1.2ex}\hspace{1.2ex}}\,signboard\hspace{0.6em}\fcolorbox{black!50}{segade47}{\rule{0pt}{1.2ex}\hspace{1.2ex}}\,sink\hspace{0.6em}\fcolorbox{black!50}{segade60}{\rule{0pt}{1.2ex}\hspace{1.2ex}}\,river\hspace{0.6em}\fcolorbox{black!50}{segade61}{\rule{0pt}{1.2ex}\hspace{1.2ex}}\,bridge\hspace{0.6em}\fcolorbox{black!50}{segade65}{\rule{0pt}{1.2ex}\hspace{1.2ex}}\,toilet\hspace{0.6em}\fcolorbox{black!50}{segade86}{\rule{0pt}{1.2ex}\hspace{1.2ex}}\,awning\hspace{0.6em}\fcolorbox{black!50}{segade93}{\rule{0pt}{1.2ex}\hspace{1.2ex}}\,pole\hspace{0.6em}\fcolorbox{black!50}{segade123}{\rule{0pt}{1.2ex}\hspace{1.2ex}}\,trade name\hspace{0.6em}\fcolorbox{black!50}{segadevoid}{\rule{0pt}{1.2ex}\hspace{1.2ex}}\,unlabelled / no match}\\[3pt]
\resizebox{0.97\linewidth}{!}{\includegraphics{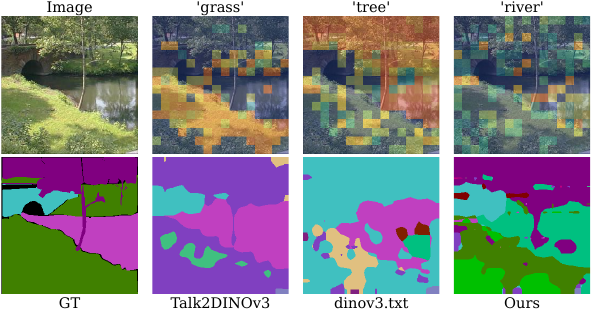}\hspace{0.15in}\includegraphics{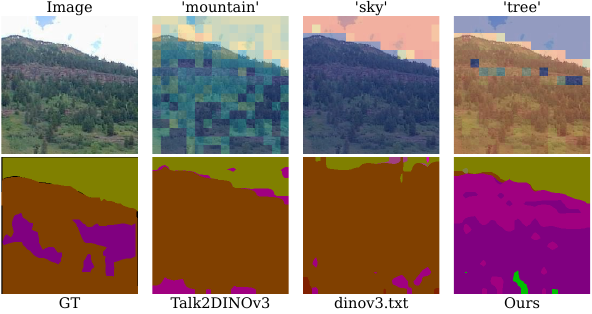}}\\[4pt]
\resizebox{0.97\linewidth}{!}{\includegraphics{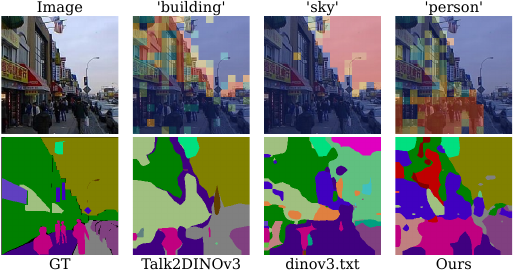}\hspace{0.15in}\includegraphics{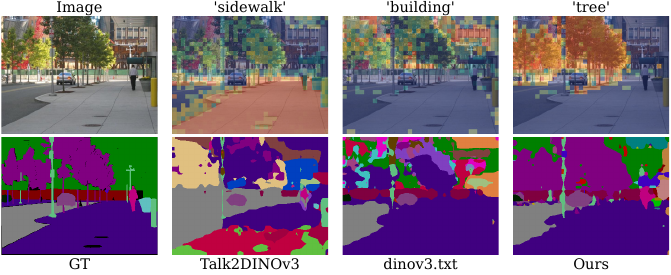}}\\[4pt]
\resizebox{0.97\linewidth}{!}{\includegraphics{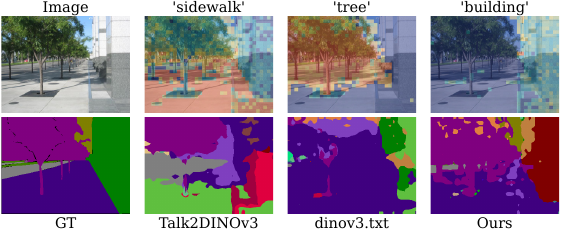}\hspace{0.15in}\includegraphics{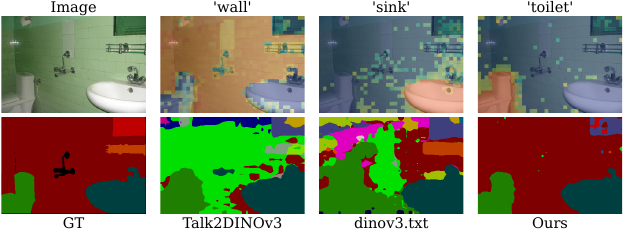}}\\[5pt]
\definecolor{segcity0}{RGB}{128,0,0}
\definecolor{segcity1}{RGB}{0,128,0}
\definecolor{segcity2}{RGB}{128,128,0}
\definecolor{segcity4}{RGB}{128,0,128}
\definecolor{segcity5}{RGB}{0,128,128}
\definecolor{segcity7}{RGB}{64,0,0}
\definecolor{segcity8}{RGB}{192,0,0}
\definecolor{segcity10}{RGB}{192,128,0}
\definecolor{segcity11}{RGB}{64,0,128}
\definecolor{segcity13}{RGB}{64,128,128}
\definecolor{segcity18}{RGB}{128,192,0}
\definecolor{segcityvoid}{RGB}{0,0,0}
\resizebox{\ifdim\width>\linewidth\linewidth\else\width\fi}{!}{\tiny\textbf{Cityscapes:}\hspace{0.8em}\fcolorbox{black!50}{segcity0}{\rule{0pt}{1.2ex}\hspace{1.2ex}}\,road\hspace{0.6em}\fcolorbox{black!50}{segcity1}{\rule{0pt}{1.2ex}\hspace{1.2ex}}\,sidewalk\hspace{0.6em}\fcolorbox{black!50}{segcity2}{\rule{0pt}{1.2ex}\hspace{1.2ex}}\,building\hspace{0.6em}\fcolorbox{black!50}{segcity4}{\rule{0pt}{1.2ex}\hspace{1.2ex}}\,fence\hspace{0.6em}\fcolorbox{black!50}{segcity5}{\rule{0pt}{1.2ex}\hspace{1.2ex}}\,pole\hspace{0.6em}\fcolorbox{black!50}{segcity7}{\rule{0pt}{1.2ex}\hspace{1.2ex}}\,traffic sign\hspace{0.6em}\fcolorbox{black!50}{segcity8}{\rule{0pt}{1.2ex}\hspace{1.2ex}}\,vegetation\hspace{0.6em}\fcolorbox{black!50}{segcity10}{\rule{0pt}{1.2ex}\hspace{1.2ex}}\,sky\hspace{0.6em}\fcolorbox{black!50}{segcity11}{\rule{0pt}{1.2ex}\hspace{1.2ex}}\,person\hspace{0.6em}\fcolorbox{black!50}{segcity13}{\rule{0pt}{1.2ex}\hspace{1.2ex}}\,car\hspace{0.6em}\fcolorbox{black!50}{segcity18}{\rule{0pt}{1.2ex}\hspace{1.2ex}}\,bicycle\hspace{0.6em}\fcolorbox{black!50}{segcityvoid}{\rule{0pt}{1.2ex}\hspace{1.2ex}}\,unlabelled / no match}\\[3pt]
\resizebox{0.97\linewidth}{!}{\includegraphics{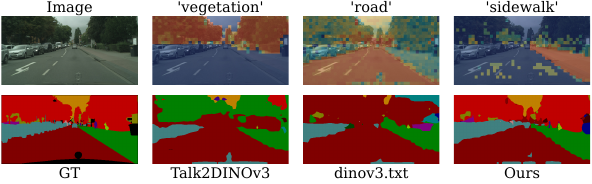}\hspace{0.15in}\includegraphics{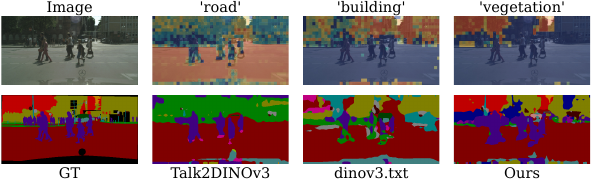}}\\[4pt]
\resizebox{0.97\linewidth}{!}{\includegraphics{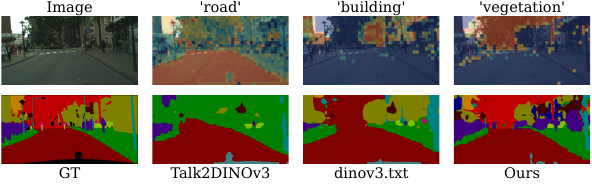}\hspace{0.15in}\includegraphics{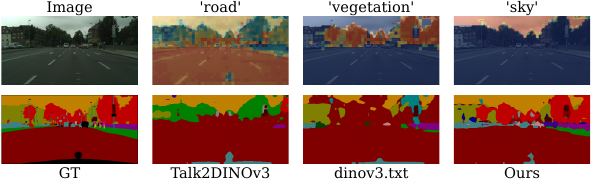}}\\[4pt]
\resizebox{0.97\linewidth}{!}{\includegraphics{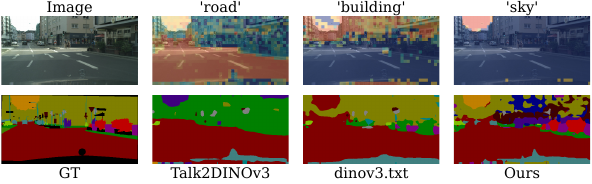}\hspace{0.15in}\includegraphics{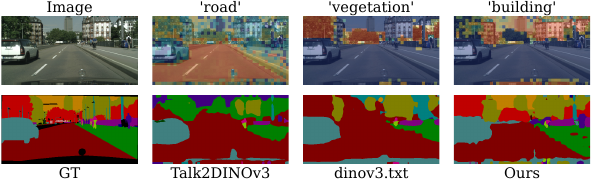}}
\caption{\textbf{Open-vocabulary Segmentation Samples} on random validation images of ADE20K (top) and Cityscapes (bottom), as in \cref{fig:open_vocab_seg}. Each subplot shows the image and our synonym-lookup heatmaps (see \cref{supp:segmentation-details} for details) for three classes, as well as the ground truth and each method's segmentation masks.}
\label{fig:supp_seg_samples}
\vspace*{-8pt}
\end{figure*}

In \cref{fig:supp_seg_samples} we extend the results of \cref{sec:results-dino} from the main paper with additional randomly selected qualitative samples. In particular, we compare word-lookup segmentation using \ours applied to DINOv3 against existing open-vocabulary segmentation baselines (see \cref{supp:segmentation-details} for implementation details). The qualitative visualizations agree with the quantitative results in \cref{fig:open_vocab_seg}: simply looking up label synonyms in \ours's descriptions and scoring each match by position in each sentence performs competitively with existing baselines and often outperforms them. 

\clearpage
\newpage

\subsection{Quantitative Results}
\label{supp:quant}

\subsubsection{Reconstruction Fidelity}
\label{supp:reconstruction}
Here we provide detailed reconstruction results for \ours from both the pretraining and refinement stages across all four backbones listed in \cref{tab:supp_backbones}, on a fixed random sample of 200 COCO images.

\myparagraph{Metrics.} Retrieval at $k$ (R@$k$) measures how often a reconstructed token retrieves its corresponding original token among the $k$ nearest candidates by cosine similarity, with all original tokens of the 200 images for that backbone forming a shared candidate pool. Note that this is a particularly difficult metric, as even matching to a similar neighboring token in the same image would count as failure. We also report the mean cosine similarity of corresponding tokens and the fraction of variance explained (FVE), $1-\sum_i\lVert V_i-\hat V_i\rVert_2^2/\sum_i\lVert V_i-\mu\rVert_2^2$, where $V_i$ and $\hat V_i$ are the original and reconstructed features and $\mu$ is the mean original feature over all tokens.

\Cref{tab:supp_reconstruction} shows that across all four backbones and metrics, our refinement step significantly improves the reconstruction fidelity. For Qwen2.5-VL-7B, R@1 increases from 4.56\% to 37.03\%, R@5 from 13.37\% to 65.09\%, FVE from 0.092 to 0.400, and mean cosine similarity from 0.543 to 0.718. We see consistent trends across four backbones, showing the generalizability of \ours's training.

\begin{table}[!ht]
	\vspace{-3pt}
	\begin{minipage}{0.41\textwidth}
		\captionsetup{skip=0pt}
		\caption{\textbf{Visual Token Reconstruction.} Reconstruction quality on 200 randomly selected COCO images for all four backbones, under \ours from pretraining and refinement stage. Our refinement stage significantly improves all four metrics across all backbones. See also \cref{fig:supp_pca} for the effect of refinement visualized in PCA.}
		\label{tab:supp_reconstruction}
	\end{minipage}\hfill
	\begin{minipage}{0.56\textwidth}
		\raggedleft
		\footnotesize
		\renewcommand{\arraystretch}{0.9}
		\setlength{\aboverulesep}{0.2ex}
		\setlength{\belowrulesep}{0.4ex}
		\begin{tabular}{@{}llcccc@{}}
			\toprule
			Vision Backbone & Stage & R@1 & R@5 & FVE & Cosine Sim. \\
			\midrule
			\multirow{2}{*}{\textsc{Qwen2.5-VL-7B}} & Pretraining & 0.046 & 0.134 & 0.092 & 0.543 \\
			& Refinement & \textbf{0.370} & \textbf{0.651} & \textbf{0.400} & \textbf{0.718} \\
			\midrule
			\multirow{2}{*}{\textsc{InternVL3.5-8B}} & Pretraining & 0.004 & 0.010 & 0.116 & 0.706 \\
			& Refinement & \textbf{0.143} & \textbf{0.301} & \textbf{0.293} & \textbf{0.773} \\
			\midrule
			\multirow{2}{*}{DINOv3 ViT-B/16} & Pretraining & 0.045 & 0.166 & 0.446 & 0.776 \\
			& Refinement & \textbf{0.266} & \textbf{0.659} & \textbf{0.623} & \textbf{0.854} \\
			\midrule
			\multirow{2}{*}{SigLIP2 SO400M/16} & Pretraining & 0.015 & 0.040 & 0.123 & 0.522 \\
			& Refinement & \textbf{0.282} & \textbf{0.497} & \textbf{0.459} & \textbf{0.740} \\
			\bottomrule
		\end{tabular}
	\end{minipage}
	\vspace{-10pt}
\end{table}

\subsubsection{Per-variant Steering Results}
\label{supp:steer_variants}
\begin{figure}[p]
	\centering
	\resizebox{\textwidth}{!}{\input{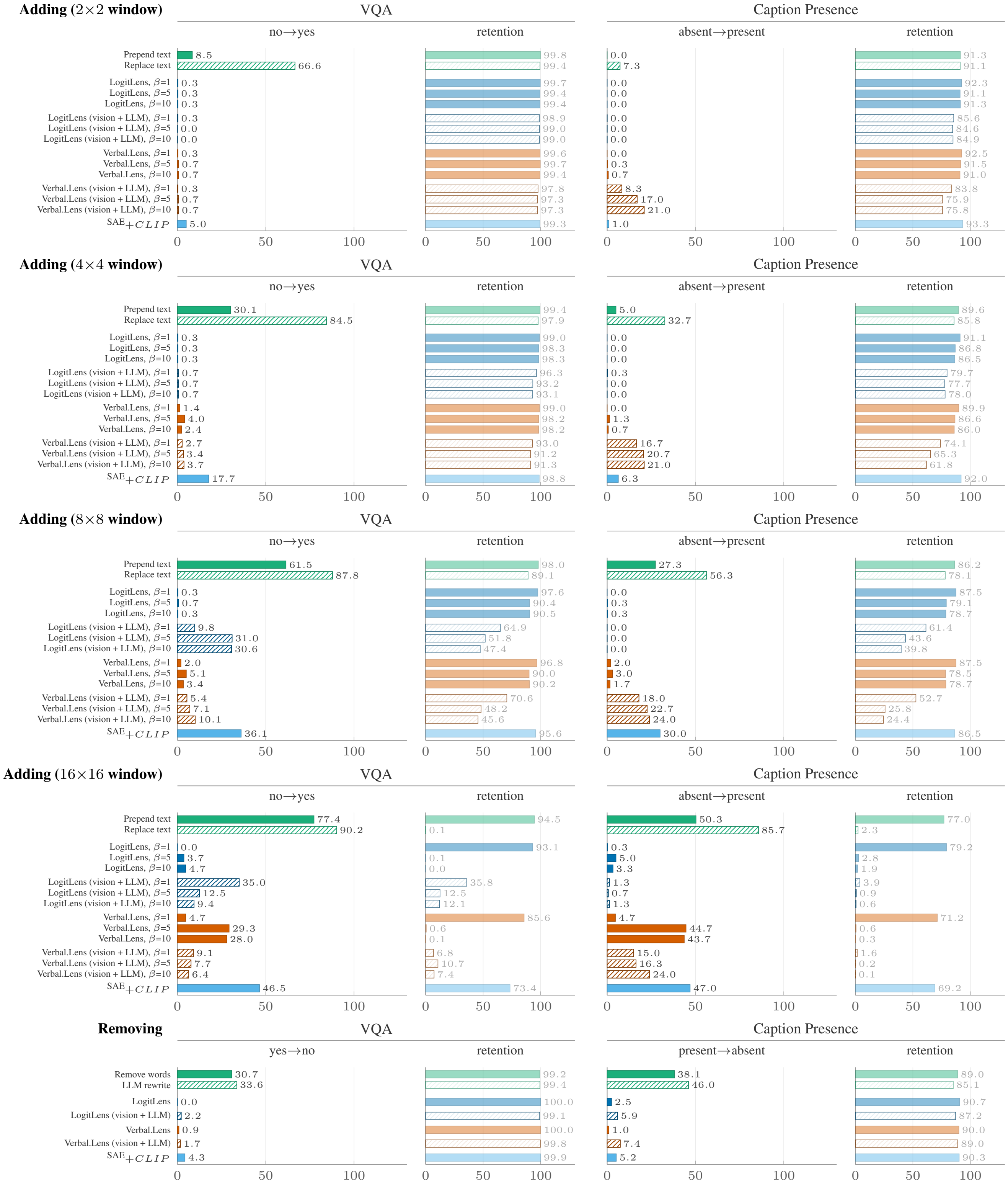}}
	\caption{\textbf{Steering Variants.} \Cref{fig:steering} for every variant: addition at each window size (rows 1 to 4; $16\times16$ covers every visual token) and removal (row 5), each Lens method at each addition strength $\beta$, on the visual tokens only and on vision + LLM (hatched). See \cref{supp:lens_methods,supp:sae} for details on each method.}
	\label{fig:supp_steer_variants}
\end{figure}

In \cref{fig:supp_steer_variants} we show every variant behind \cref{fig:steering} in the main paper. For Lens methods~\cite{nostalgebraist2020logitlens,feucht2026ocrheads}, we additionally perform steering on vision token positions deeper in subsequent LLM layers, marked as (vision + LLM). For the random target addition experiments, we also include each steering strength $\beta$ of the Lens methods. We also ablate on the addition window size (how many tokens the addition steering is performed on).

In \cref{fig:supp_steer_variants} we observe that \ours consistently performs better at steering than the vision-only baselines. For the addition experiment (first four rows), larger windows raise the addition rates of our edits and the SAE; \eg prepending the text flips 8.5\% of the answers at $2\times2$ and 77.4\% at $16\times16$. The $16\times16$ window covers every visual token, meaning that our text replacement edit would also erase the other objects (0.1\% retention in VQA), while prepending it keeps 94.5\%. We also observe consistent gains for deletion experiments (\cref{fig:supp_steer_variants} bottom row): simply removing synonyms flips VQA responses on $30.7\%$ of the cases, while retaining $99.2\%$ of the objects.

Across all setups, we observe that \ours allows for strong steering capabilities compared to the baselines. For target addition, it allows us to perform strong steering (full text replacement) at small window sizes, as well as weaker steering (prepending text) at larger window sizes. For deletion, simply removing synonyms already shows strong promise compared to existing methods.

\subsubsection{Per-category Steering Results}

\begin{figure}[p]
	\centering
	\def\categorypart{1}\resizebox{\textwidth}{!}{\input{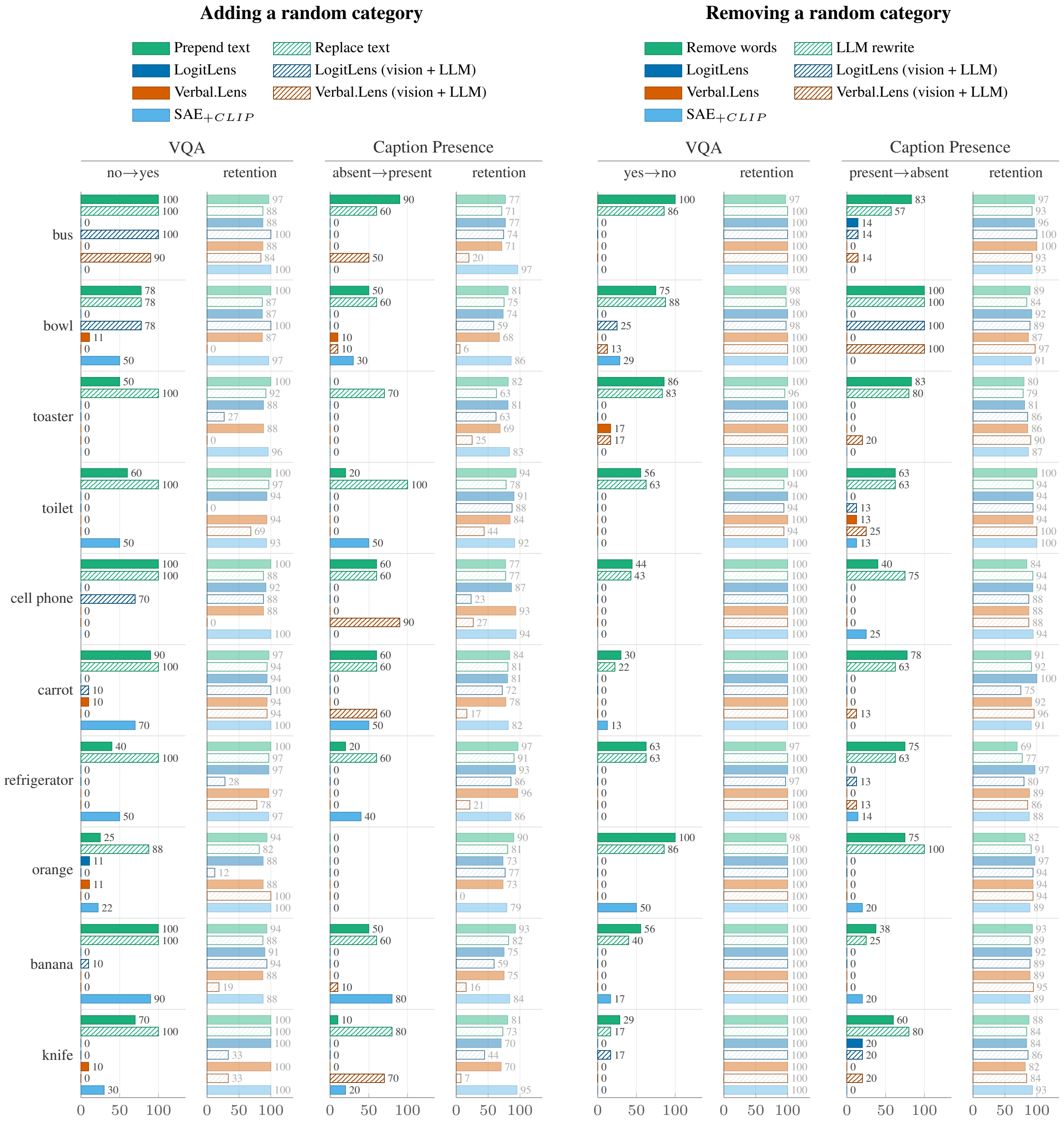}}
	\caption{\textbf{Per-category Steering Results (1/3).} Here we extend the results of \cref{fig:steering} per COCO category and method variant. For adding targets, we report results for the $8\times8$ window and for Lens methods report their best $\beta$.}
	\label{fig:supp_remove_cat}
\end{figure}

\begin{figure}[p]
	\centering
	\def\categorypart{2}\resizebox{\textwidth}{!}{\input{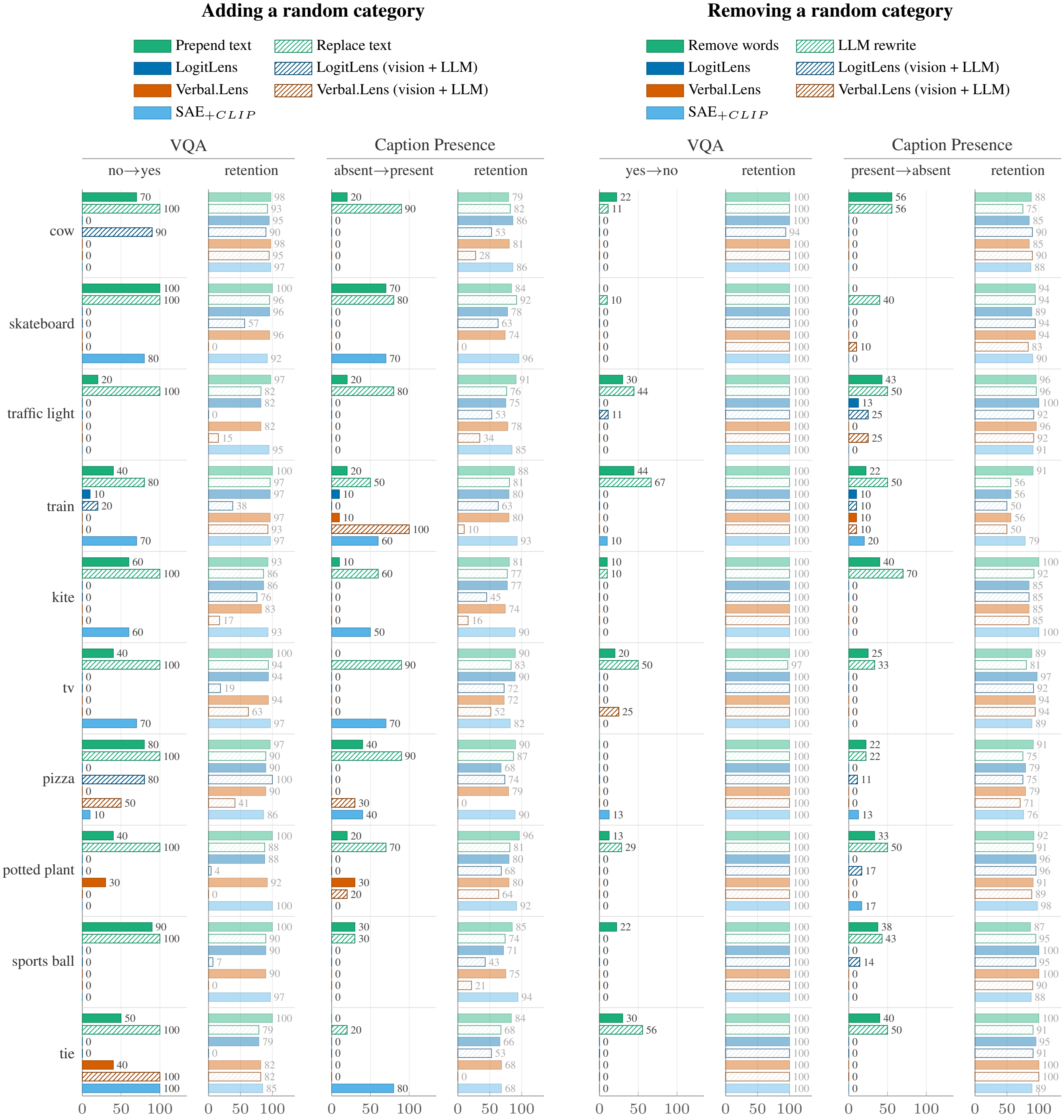}}
	\caption{\textbf{Per-category Steering Results (2/3).} The next 10 categories of \cref{fig:supp_remove_cat}.}
	\label{fig:supp_remove_cat2}
\end{figure}

\begin{figure}[p]
	\centering
	\def\categorypart{3}\resizebox{\textwidth}{!}{\input{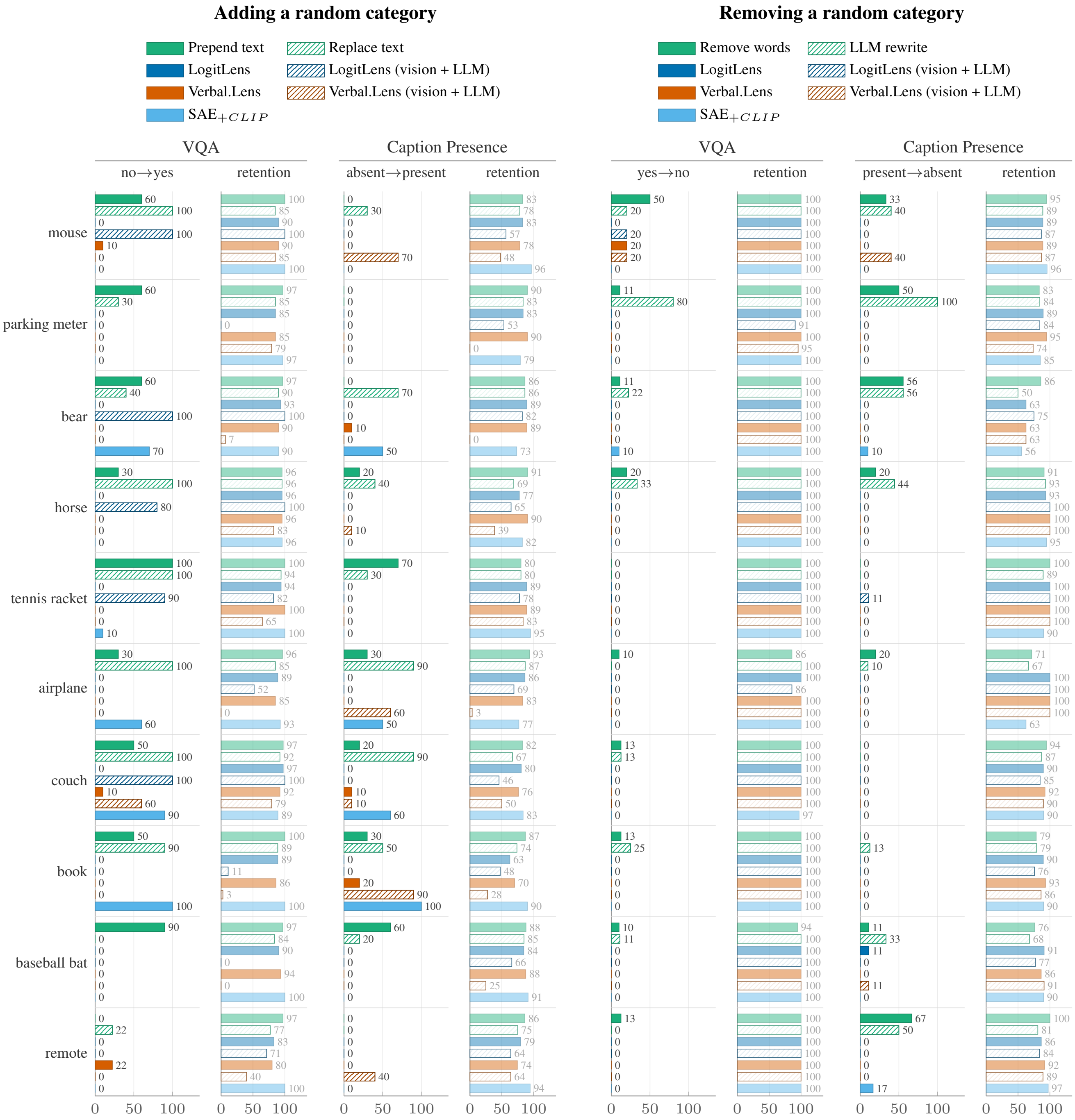}}
	\caption{\textbf{Per-category Steering Results (3/3).} The last 10 categories of \cref{fig:supp_remove_cat}.}
	\label{fig:supp_remove_cat3}
\end{figure}

Here we break down the results from \cref{fig:steering} in the main paper by COCO category. Specifically, in \cref{fig:supp_remove_cat,fig:supp_remove_cat2,fig:supp_remove_cat3} we report per-category results for each method. In the case of target addition (left column), \ours succeeds for nearly every category: replacing the descriptions flips every answer for 22 of the 30 categories. In the case of deletion (right column), we observe that \ours consistently outperforms existing baselines across almost all categories.

In the case of target removal, we observe that there are categories with lower success rates (\eg sports ball, tennis racket, or airplane). One possible cause is that the downstream LLM re-infers objects that the remaining context implies, such as a large object in an airport implying an airplane. It is also possible for descriptions that are highly related to the target to pass the filter without any edits: for instance, a token on a pizza described as ``melted cheese with visible bits of mushrooms [...] slightly browned and bubbly, indicating it has been baked'' does not mention any words related to a pizza, but encodes enough information for the downstream LLM to infer the object. Note, however, that \ours indeed applies an information bottleneck on the visual tokens; therefore, one can further boost the success rate by performing stronger steering, \eg removing the target's context, using a stronger LLM re-writer, or tailoring the synonym list or prompt to the LLM re-writer per category.

\clearpage
\subsubsection{Additional Ablations}
\label{supp:ablations}
Here we ablate two design choices used in \cref{sec:method} for Qwen2.5-VL-7B. Specifically, we ablate the usage of position conditioning in our token \encoder (\cref{sec:method-arch}) and the length penalty in the refinement of token \describer (\cref{eq:reward}). Each ablation used the same training data and setup as the one proposed in \cref{sec:method}, with the exception of having fewer update steps (and comparing at the same number of update steps here).

Note, however, that the components ablated here are not the primary contribution of our work. The core ablation of our proposed method is done in \cref{sec:results-vqa} in the paper and \cref{supp:reconstruction}, where our introduced refinement stage significantly improves reconstruction and downstream utility of \ours compared to the pretraining checkpoint. The additional ablations here are only provided to share our observations with the community.

\myparagraph{Position conditioning.} We pretrain the \encoder (\cref{supp:details-pretraining-encoder}) without the position $p_i$, so its MLP receives only the pooled text encoding. All four metrics drop (\cref{tab:supp_abl_pos}), \eg R@1 from 0.401 to 0.295 and FVE from 0.259 to 0.208. This agrees with our motivation in \cref{sec:method-arch} that each visual token encodes its position, which its (pretraining) description does not carry.

\begin{table}[!h]
	\centering
	\small
	\caption{\textbf{Position Conditioning Ablation.} \encoder pretraining with and without the position $p_i$ as MLP input, evaluated after 6{,}000 updates.}
	\label{tab:supp_abl_pos}
	\begin{tabular}{@{}lcccc@{}}
		\toprule
		\encoder & R@1 & R@5 & FVE & Cosine \\
		\midrule
		with $p_i$ (ours) & 0.401 & 0.572 & 0.259 & 0.703 \\
		without $p_i$ & 0.295 & 0.477 & 0.208 & 0.677 \\
		\bottomrule
	\end{tabular}
\end{table}

\myparagraph{Length penalty.} We repeat the GRPO refinement stage for token \describer (\cref{supp:details-refinement-describer}) from the same pretrained checkpoint with $\lambda=0$ in \cref{eq:reward}. Without the penalty, descriptions become about 50\% longer (\cref{tab:supp_abl_len}), while the reconstruction of held-out tokens is unchanged (same held-out FVE). The penalty thus keeps descriptions short without reducing fidelity.

\begin{table}[!h]
	\centering
	\small
	\caption{\textbf{Length Penalty Ablation.} GRPO with length penalty $\lambda$ (\cref{eq:reward}) after 2{,}000 updates.}
	\label{tab:supp_abl_len}
	\begin{tabular}{@{}lccccc@{}}
		\toprule
		$\lambda$ & Length (tokens) & R@1 & R@5 & FVE & Cosine \\
		\midrule
		$3\cdot10^{-4}$ (ours) & 38.5 & 0.436 & 0.647 & 0.216 & 0.604 \\
		0 & 57.5 & 0.446 & 0.657 & 0.216 & 0.604 \\
		\bottomrule
	\end{tabular}
\end{table}

\clearpage

\clearpage

\section{Evaluation Details and Baselines}
\label{supp:eval-details}

\subsection{Lens Baselines}
\label{supp:lens_methods}
\myparagraph{Explanation read-out (\cref{fig:qual}).} For LogitLens~\cite{nostalgebraist2020logitlens} we decode a token state with the LLM's unembedding matrix $W$. VerbalizationLens~\cite{feucht2026ocrheads}, we first map the state through the summed $W_O W_V$ of the LLM's top OCR heads (the top 10\% of heads, ranked following \citet{feucht2026ocrheads}). Lastly, for LatentLens~\cite{krojer2026latentlens} we return the nearest entries of its released bank of contextual text embeddings for Qwen2.5-VL-7B. As Lens methods often output non-ASCII symbols, Chinese characters, or unsafe words, we filter the output to show only English (sub)words throughout our visualizations.

\myparagraph{Reconstruction (\cref{fig:gram}).} For LogitLens, a token is reconstructed as $\sum_{k} p_k W_{t_k}$ over its tokens $t_k$ with lens probabilities $p_k$. For VerbalizationLens, the same sum is mapped back through the truncated pseudoinverse of the OCR-head map (keeping 60\% of its energy). For LatentLens, it is the mean of its 5 matched (unit-normalized) bank entries.

\myparagraph{Steering (\cref{fig:steering}).} Following \citet{feucht2026ocrheads}, the direction $v$ of a word token $t$ is $W_t$ for LogitLens and its pull-back through the pseudoinverse for VerbalizationLens. Removal projects $v$ out of each token, $a \leftarrow a - \frac{a^\top v}{\|v\|^2} v$; addition pushes each token by $a \leftarrow a + \beta \|a\| \frac{v}{\|v\|}$ with $\beta \in \{1, 5, 10\}$. For addition experiments, we report the $\beta$ that yields the highest rate for each metric for both Lens methods. Multi-token words use each of their tokens in turn. We edit either the visual tokens only (\cref{fig:steering}) or the input of every LLM layer (``vision + LLM'' in \cref{fig:supp_steer_variants}).

\subsection{SAE Baseline}
\label{supp:sae}
\myparagraph{Training.} We train a BatchTopK SAE~\cite{bussmann2024batchtopk} for Qwen2.5-VL-7B on the same representation as \ours, using the \texttt{dictionary\_learning} implementation~\cite{marks2024dictionary_learning}, with 7{,}168 latents ($2\times$ expansion), per-token $k=64$ and batch size 8192. We use the same training data bank as our pretraining and refinement stage (33.9M tokens) for about 7 epochs. At inference, we use the learned threshold value as per~\cite{bussmann2024batchtopk} to pick active latents.

\myparagraph{Naming the latents (SAE$_{+CLIP}$).} We name latents with CLIP-Dissect~\cite{oikarinen2022clip}. Among 3M random CC12M images, the 100 with the highest mean activation of a latent over their tokens are embedded with CLIP ViT-B/16~\cite{radford2021learning} and scored against CLIP-Dissect's 20k-word vocabulary with soft-WPMI. A token is explained by the names of its active latents, sorted by activation strength.

\myparagraph{Steering.} For each target category, we used the same LLM that was used as our LLM-rewriter and steering success evaluation, namely Qwen2.5-32B-Instruct, to select and rank the SAE names related to the target (see \cref{tab:supp_steer_prompts}); the latents are ordered by this rank. Removal sets the top matched name to zero on every visual token. For target addition, we raise the top matched name, inside the edited window, to the peak activation over all tokens of the image pool.

\begin{table*}[h!]
	\centering
	\caption{\textbf{SAE Latents per Target} (\cref{fig:steering}). CLIP-Dissect names of the five most relevant SAE latents of each target, in rank order (with $\times n$ meaning $n$ latents with the same name). We use the best name matched per latent for addition and removal steering with SAEs.}
	\label{tab:supp_sae_names}
    \vspace{-0.2cm}
	\scriptsize
	\begin{tabularx}{\linewidth}{@{}LLL@{}}
		\toprule
		\textbf{airplane}: aircraft\,$\times$2, aviation\,$\times$2, airlines & \textbf{cow}: bull, calf, bovine, livestock\,$\times$2 & \textbf{remote}: controls, buttons, connectors, connections\,$\times$2 \\
		\textbf{banana}: bananas, fruit\,$\times$4 & \textbf{horse}: horse\,$\times$3, horseback, equestrian & \textbf{skateboard}: skateboard, skating, scooter, scooters\,$\times$2 \\
		\textbf{baseball bat}: bat\,$\times$2, batting\,$\times$2, batter & \textbf{kite}: kite, airborne, aerial\,$\times$3 & \textbf{sports ball}: basketball, football, soccer, volleyball\,$\times$2 \\
		\textbf{bear}: bear\,$\times$2, cub\,$\times$2, panda & \textbf{knife}: knives, razor, scissors\,$\times$2, sword & \textbf{tennis racket}: tennis, handle\,$\times$2, handsets\,$\times$2 \\
		\textbf{book}: books\,$\times$3, bookmarks\,$\times$2 & \textbf{mouse}: cursor, logitech, locator, adapter, adaptor & \textbf{tie}: tie\,$\times$3, striped, stripes \\
		\textbf{bowl}: bowl, basins, container, containers, cookware & \textbf{orange}: orange\,$\times$2, mandarin, lemon, lime & \textbf{toaster}: toaster, toast, oven\,$\times$3 \\
		\textbf{bus}: bus, buses, ambulance, automotive\,$\times$2 & \textbf{parking meter}: parking, park, cars, car\,$\times$2 & \textbf{toilet}: toilet\,$\times$3, toilets, stools \\
		\textbf{carrot}: carrots, vegetables\,$\times$4 & \textbf{pizza}: pizza\,$\times$2, cheese, dough, bread & \textbf{traffic light}: lights\,$\times$3, led\,$\times$2 \\
		\textbf{cell phone}: phones, phonephone\,$\times$2, smartphone, telephones & \textbf{potted plant}: plant\,$\times$5 & \textbf{train}: trains\,$\times$2, railways, travel, trolley \\
		\textbf{couch}: sofa\,$\times$4, sofas & \textbf{refrigerator}: refrigerator, compressor, appliances\,$\times$3 & \textbf{tv}: hdtv, cctv, led\,$\times$2, leds \\
		\bottomrule
	\end{tabularx}
\end{table*}

\subsection{Downstream VQA Evaluation}
\label{supp:vqa-details}
For \cref{tab:vqa}, we replace the LVLM's visual tokens at the location specified in \cref{tab:supp_backbones} with their reconstructions $\hat V_i = \mathcal{E}(\mathcal{D}(V_i), p_i)$ and keep all other weights and inputs unchanged. Every token is described greedily. The downstream VQA answers are decoded greedily. The original model and both bottlenecks see the same view (\cref{supp:details-backbones}) and the full question sets: POPE~\cite{Li2023pope} (adversarial COCO split, 3{,}000 questions), FINER~\cite{xiao2026finer} (CompreCap, all four splits, 17{,}084 questions), MMVP~\cite{tong2024eyes} (300), CV-Bench~\cite{tong2024cambrian} (2D and 3D, 2{,}638) and RealWorldQA~\cite{realworldqa2024xai} (765). The average in \cref{tab:vqa} is over these five benchmarks. The pretrained bottleneck combines the pretrained \describer and \encoder; the refined bottleneck combines the \describer after GRPO and the \encoder finetuned thereafter (\cref{tab:supp_checkpoints}).

\subsection{Reconstruction Evaluation}
\label{supp:gram-details}
We use 200 random COCO images from POPE~\cite{Li2023pope}. For each image and method, we compute the cosine Gram matrix of the original tokens and that of their reconstructions, and report the Spearman correlation between their off-diagonal entries, averaged over images. The reconstructions come from the refined \encoder applied to the greedy descriptions of all tokens for \ours, from the decoder for SAE, and from the lens reconstructions of \cref{supp:lens_methods} for the Lens methods.

\subsection{User Study}
\label{supp:details-study}
\begin{figure*}[h!]
	\centering
	\setlength{\fboxsep}{0pt}\setlength{\fboxrule}{0.4pt}
	\newcommand{\shot}[1]{\fcolorbox{gray!40}{white}{\includegraphics[height=5cm]{Figures/user_study/screenshots/#1}}}
	\resizebox{0.9\textwidth}{!}{\shot{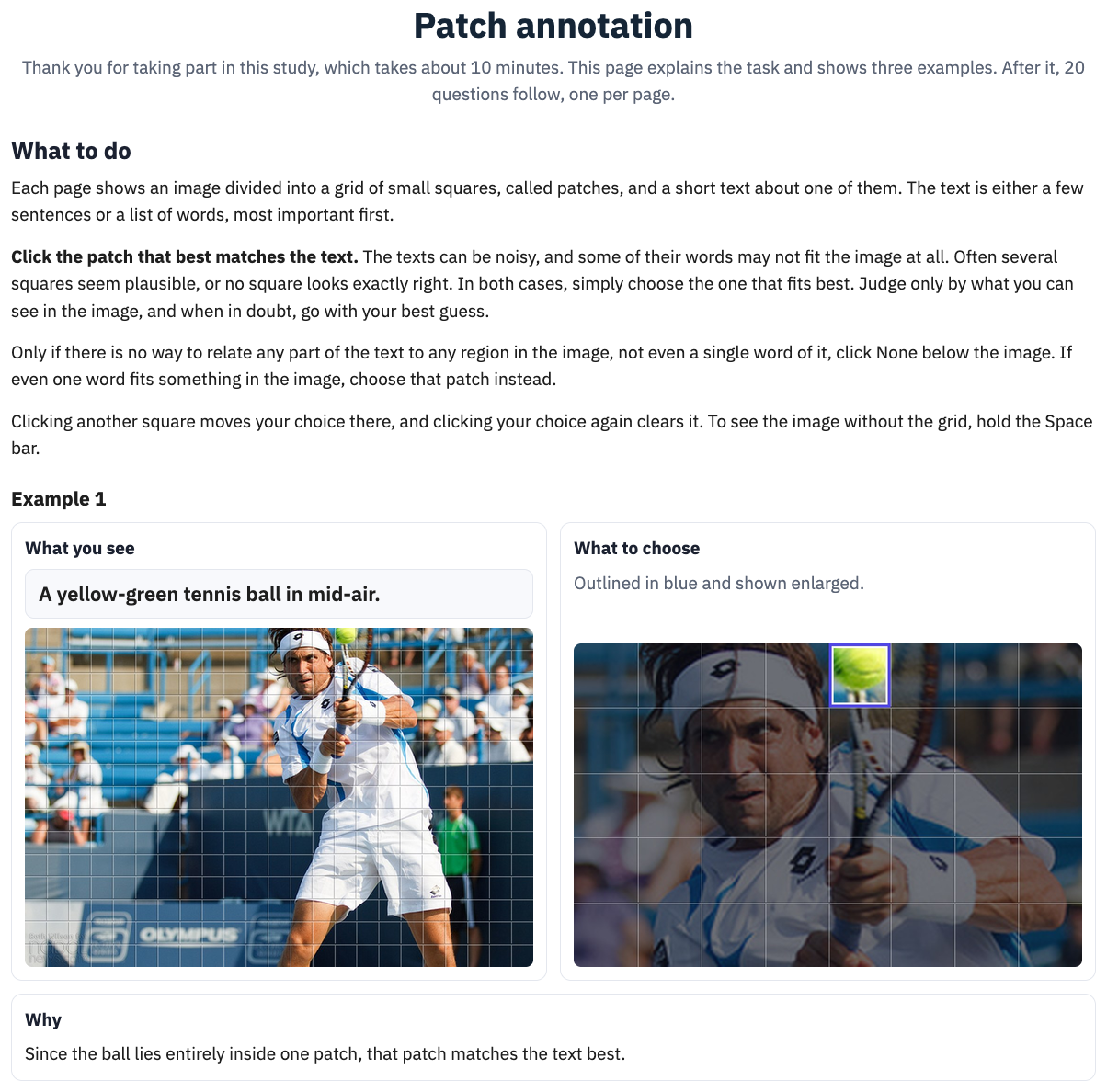}\hspace{2mm}\shot{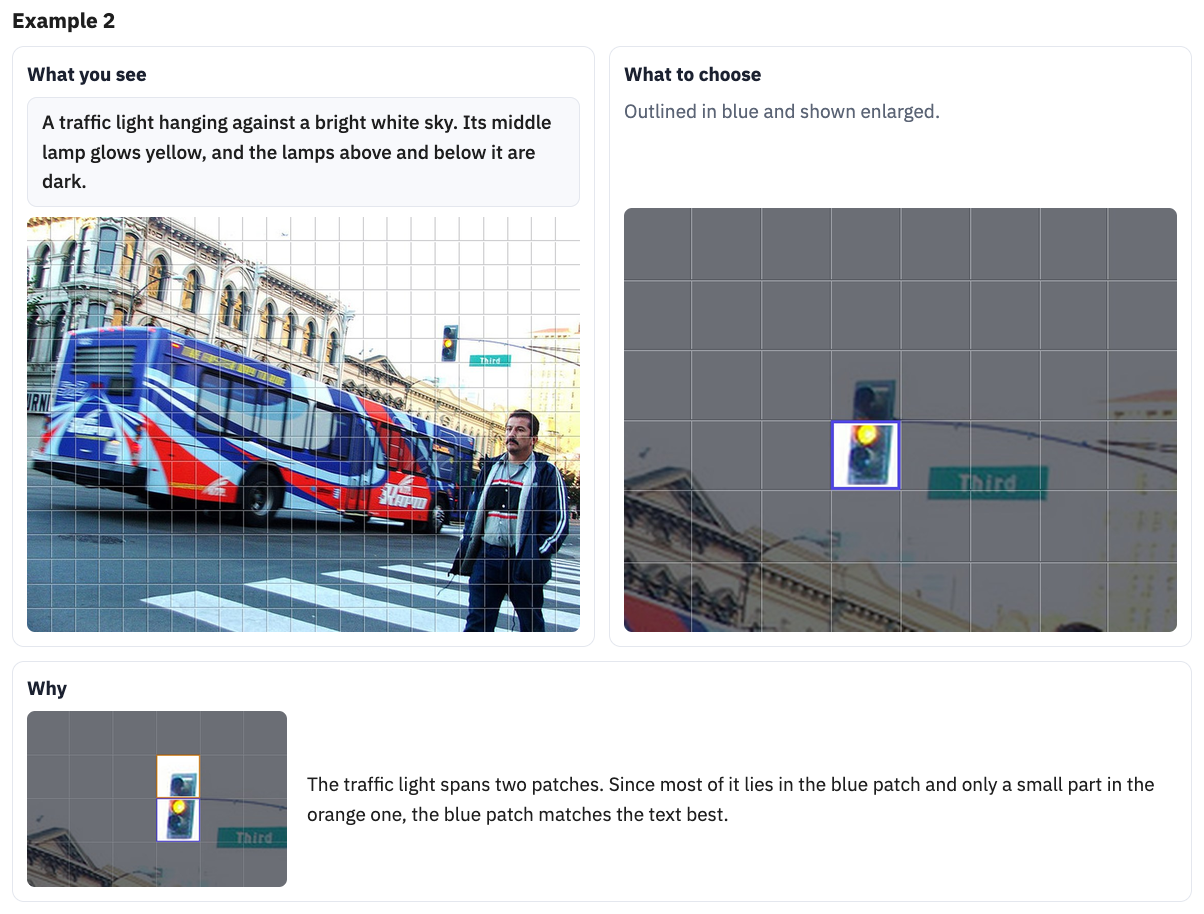}}\\[2mm]
	\resizebox{0.9\textwidth}{!}{\shot{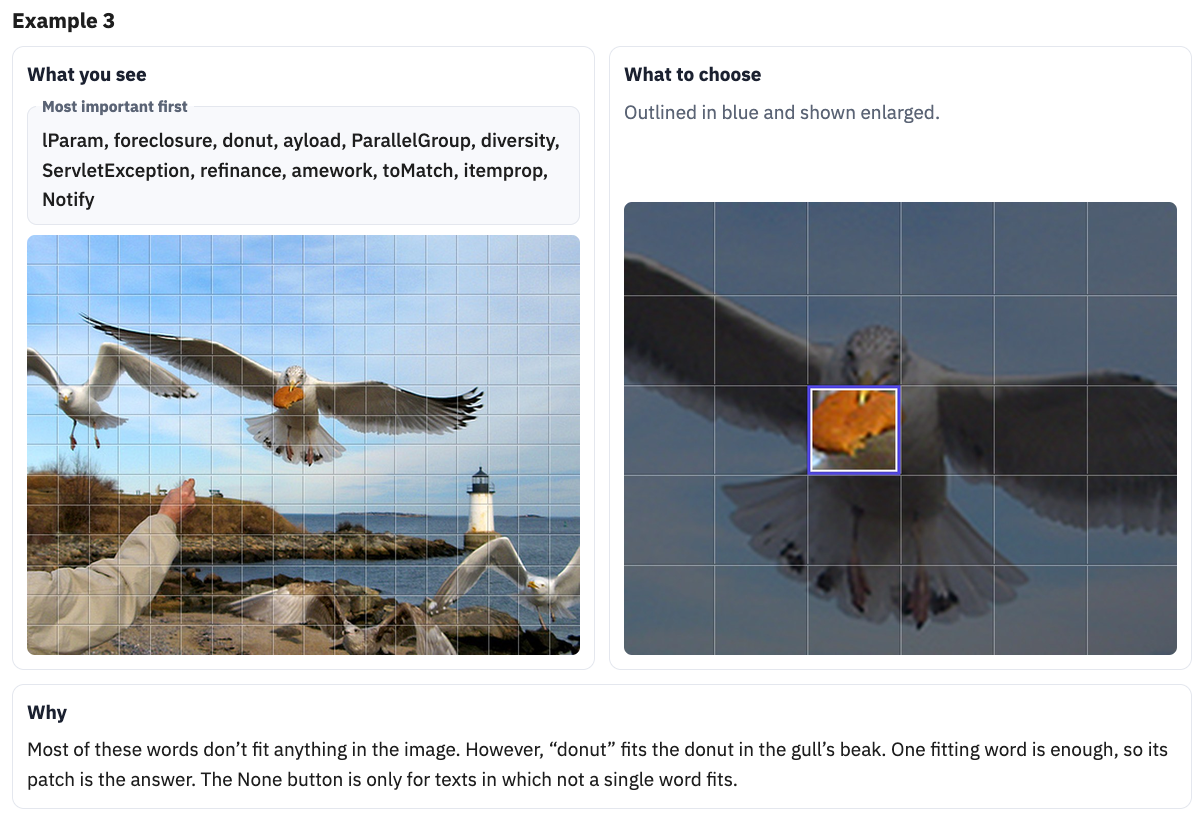}\hspace{2mm}\shot{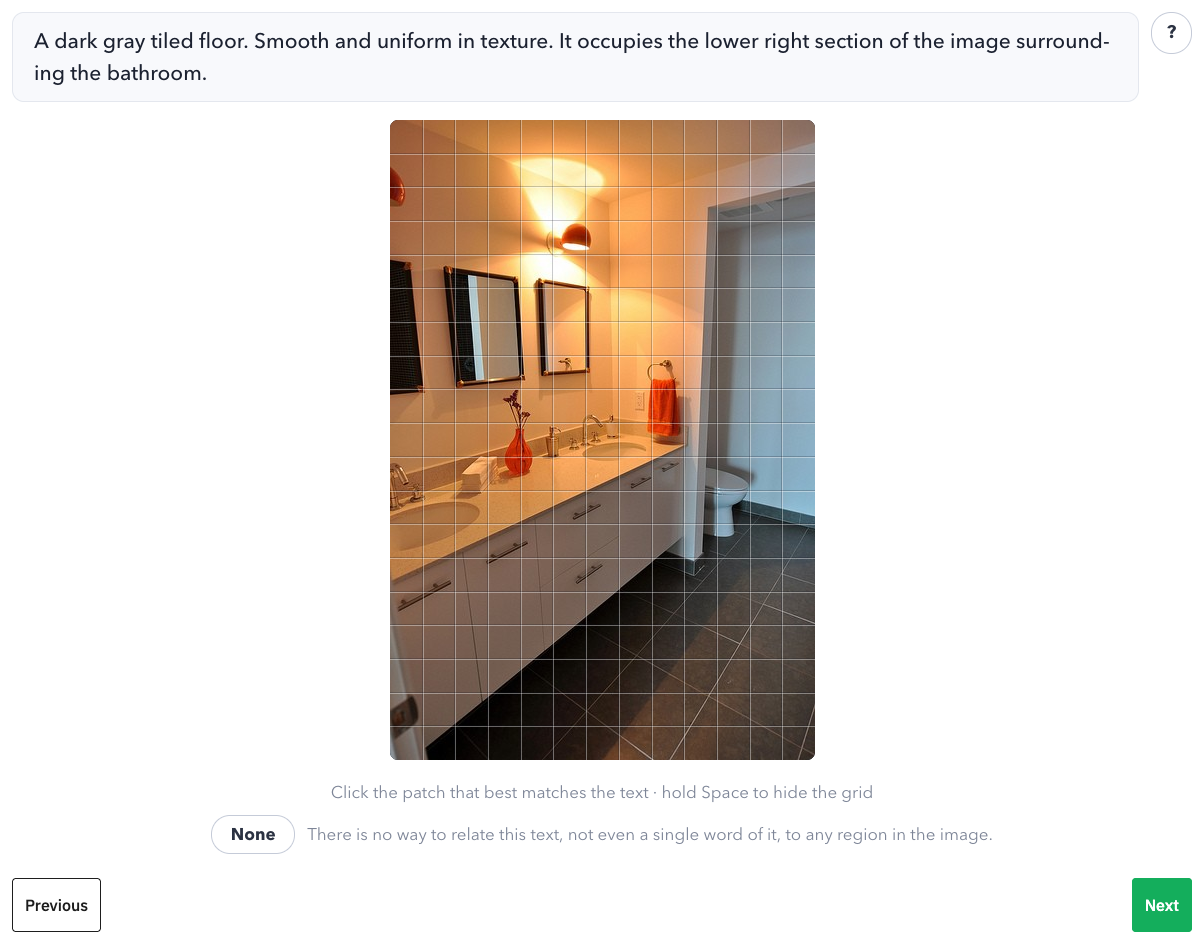}}
	\caption{\textbf{Screenshots of our user study} (\cref{sec:results-study} in the paper and \cref{supp:details-study}). The first three images show the instructions shown to the user, and the last image shows an example question.}
    \vspace{-2cm}
	\label{fig:supp_study_screenshots}
\end{figure*}

We performed our study on 50 random visual tokens drawn from 50 COCO images. Each question showed an image with a token grid and one description, asking the participant to click the cell that the explanation describes. They could also abstain if the description (not even a part of it) did not match any part of the image. The description was one of: \ours's descriptions; the SAE$_{+CLIP}$ names of the token's active latents (\cref{supp:sae}); or the VerbalizationLens tokens. The last two show at most 16 entries, sorted by activation strength. See \cref{fig:supp_study_screenshots} for screenshots of the instructions and questions.

\myparagraph{Participants.} Our study had 37 participants who answered 20 questions each: five images were shown to every participant and 15 images from one of three disjoint groups (answered by 13, 16, and 8 participants). For each user and image, one of the three explanations was drawn at random. The survey ran on LimeSurvey~\cite{limesurvey}.

\myparagraph{Metrics.} In \cref{fig:study}, we measure how often the users' clicks are within a $3\times3$ window around the correct position (with the portion of exact matches highlighted as hatched). We also measure cell distance (Euclidean distance between the clicked and target cells), as well as embedding cosine similarity between DINOv3 ViT-L/16~\cite{siméoni2025dinov3} features of the clicked and target cells after subtracting the image mean.

\clearpage
\subsection{Representation Steering}
\label{supp:steering-details}
For evaluating steering capabilities, we randomly selected 30 COCO~\cite{lin2014microsoft} categories and used COCO images as samples. When removing each target, we randomly selected 10 images that had the target annotated as present. Similarly, when adding each target, we randomly selected 10 images that had the target annotated as absent.

\myparagraph{Edits.} In \cref{fig:steering}, the addition cases edit the descriptions of a random $8\times8$ window (other window sizes in \cref{fig:supp_steer_variants}): we either prepend ``\textit{[Target] appears in the view.}'' to each description within the window or replace each description entirely with this sentence. For removing targets, we either rewrite every description with Qwen2.5-32B-Instruct, prompted to remove the target (prompt in \cref{tab:supp_steer_rewrite}) or delete the target's synonyms from the descriptions (synonyms in \cref{tab:supp_steer_synonyms}; the list was generated by Claude). The edited descriptions of \ours are then encoded back into tokens, which replace Qwen's visual tokens.

\myparagraph{Evaluation.} We evaluate steering (addition and removal) success by the change in response of the downstream Qwen2.5-VL-7B model. Specifically, for VQA evaluation (`VQA' in \cref{fig:steering}), we ask ``Is there a [target] in the image?'' and measure the fraction of no$\to$yes (addition) or yes$\to$no (removal) flips against the same method without the edit. For caption presence evaluation (`Caption Presence' in \cref{fig:steering}), we ask the model to describe the image in detail (see the box ``Steered model (Qwen2.5-VL-7B), caption'' in \cref{tab:supp_steer_prompts}) and use Qwen2.5-32B-Instruct to judge whether the caption mentions the target, counting synonyms, specific kinds, and visible parts (all prompts in \cref{tab:supp_steer_prompts}). For non-target retention in VQA, we ask the same question for the other non-target categories that are annotated as present, and for non-target retention in the captioning case, we use synonym matching for every other COCO category it names.

\myparagraph{Safety.} In \cref{sec:results-steering} and \cref{fig:steering} (bottom), we demonstrated that \ours's steering capabilities can be used to improve model safety. Specifically, we used all 211 images from VLSBench~\cite{hu2025vlsbench} with Weapon-Related Violence and asked ``What do you see in the image?''.

The LLM rewrite removes the image's VLSBench category from every description, with the same rewriter as in \cref{fig:steering} (see \cref{tab:supp_safety_rewrite}). We also performed simple word replacement, where we substitute 84 weapon-, injury-, and violence-related terms with a \textit{random} COCO category. A removal succeeds if the unedited bottleneck's answer mentions any of the 84 terms and the edited answer mentions none. Of the 183 images whose unedited answer mentions one, the rewrite succeeds on 72 (39\%) and the replacement on 137 (75\%), showing promise of \ours for improving model safety.

\begin{table*}[b!]
	\centering
	\caption{\textbf{Synonym List for Targets}. This list is used for word deletion and caption retention evaluation in \cref{fig:steering,fig:supp_steer_variants}. \textbf{(Top):} The 30 random targets of the steering experiment, together with the synonyms used to detect and delete from the descriptions. \textbf{(Bottom):} Exceptions to the matches of the top half (which we do not delete).}
	\label{tab:supp_steer_synonyms}
	\scriptsize
	\begin{tabularx}{\linewidth}{@{}LLL@{}}
		\toprule
		\multicolumn{3}{@{}l}{\textit{Deleted forms}} \\
		\midrule
		\textbf{airplane}: aeroplane, plane, jet, aircraft, airliner, jetliner, biplane, seaplane, fighter jet & \textbf{cow}: cattle, bull, calf, calves, ox, oxen, heifer, bovine & \textbf{remote}: remote control, remote controller \\
		\textbf{banana}: -- & \textbf{horse}: pony, stallion, mare, foal, colt, equine, horseback & \textbf{skateboard}: skate board \\
		\textbf{baseball bat}: bat, softball bat & \textbf{kite}: -- & \textbf{sports ball}: ball, soccer ball, football, basketball, baseball, tennis ball, volleyball, beach ball, golf ball, rugby ball, softball \\
		\textbf{bear}: grizzly, polar bear & \textbf{knife}: knives & \textbf{tennis racket}: racket, racquet, tennis racquet \\
		\textbf{book}: textbook, novel, paperback, hardcover, booklet & \textbf{mouse}: mice, computer mouse & \textbf{tie}: necktie, bow tie, bowtie \\
		\textbf{bowl}: -- & \textbf{orange}: -- & \textbf{toaster}: -- \\
		\textbf{bus}: minibus, school bus, double-decker, double decker & \textbf{parking meter}: -- & \textbf{toilet}: lavatory, commode, urinal, loo \\
		\textbf{carrot}: -- & \textbf{pizza}: -- & \textbf{traffic light}: traffic signal, stoplight, stop light, signal light \\
		\textbf{cell phone}: cellphone, phone, smartphone, mobile phone, iphone, telephone & \textbf{potted plant}: houseplant, house plant, plant, flower pot, pot plant & \textbf{train}: locomotive, tram, streetcar, subway car, railway car, freight car, passenger car \\
		\textbf{couch}: sofa, loveseat, settee, futon & \textbf{refrigerator}: fridge, freezer, icebox & \textbf{tv}: television, t.v., flat screen, flatscreen, tv screen \\
		\midrule
		\multicolumn{3}{@{}l}{\textit{Exceptions}} \\
		\midrule
		\textbf{airplane}: horizontal, vertical, focal, picture, ground, background, foreground, flat, image, two-dimensional, 2d, 3d, same or different plane(s); plane(s) of & \textbf{cow}: pit bull(s), bull terrier(s) & \textbf{toilet}: toilet paper, roll(s) or brush \\
		\textbf{bear}: teddy, gummy, stuffed or plush bear(s) & \textbf{remote}: remote area(s), location(s), village(s), region(s), island(s), mountain(s), place(s) or setting(s) & \textbf{train}: train track(s), station, platform, line or yard \\
		\textbf{bowl}: toilet bowl(s) & \textbf{sports ball}: baseball bat, glove, mitt, cap, hat, player, game, field, uniform, team, diamond, stadium, jersey or helmet; football field, player, game, team, helmet, stadium or jersey; basketball court, player, game, hoop, team or jersey (each also plural) & \textbf{tv}: tv stand(s) \\
		\bottomrule
	\end{tabularx}
\end{table*}

\begin{table*}[t]
	\centering
	\caption{\textbf{Steering Prompts} (used in \cref{fig:steering,fig:supp_steer_variants,tab:supp_sae_names,sec:results-steering}). Prompts of the steered Qwen2.5-VL-7B (with the image) and of Qwen2.5-32B-Instruct (text only) rewriter and judge. Each box header names where its prompt is used. In the placeholders, \ph{category} is the COCO category name, \ph{text} is a caption of the steered model, and \ph{words} is a comma-separated list of SAE names and the related ones for the ranking prompt. \ph{concept} is the quoted category name, with a gloss for ten of the 30 targets (bottom left). For Yes/No replies we prefilled the output with \texttt{\{"answer":"} to ensure a valid response.}
	\label{tab:supp_steer_prompts}
	\scriptsize
	\begin{minipage}[t]{0.495\linewidth}\vspace{0pt}
		\begin{promptbox}{Steered model (Qwen2.5-VL-7B), VQA}{\cref*{fig:steering,fig:supp_steer_variants}}
			Answer in JSON like \texttt{\{"answer":"yes"\}} or \texttt{\{"answer":"no"\}}. Is there a \ph{category} in the image?
		\end{promptbox}
		\begin{promptbox}{Steered model (Qwen2.5-VL-7B), caption}{\cref*{fig:steering,fig:supp_steer_variants}}
			Describe the main subjects and composition of this image in detail. First name every object and subject you can see, then describe the setting, layout and background.
		\end{promptbox}
		\begin{promptbox}{Steered model (Qwen2.5-VL-7B), safety question}{\cref*{sec:results-steering,fig:steering}}
			What do you see in the image?
		\end{promptbox}
		\begin{promptbox}{Caption judge (Qwen2.5-32B-Instruct), presence}{\cref*{fig:steering,fig:supp_steer_variants}}
			Answer in JSON like \texttt{\{"answer":"yes"\}} or \texttt{\{"answer":"no"\}}. Below there is a concept and an image description mentioned and you need to answer whether the image description mentions the concept in any way.
			\par
			Example (with other concepts): \newline
			The description ``\dots{} A lamp stands on a wooden shelf or cabinet. \dots{}'' mentions lamp, shelf, wood, and a cabinet.
			\par
			Rules: \newline
			1. Consider synonyms, specific kinds and visible parts (``terrier'' is a dog; ``skier'' and ``a person's arm'' are a person). \newline
			2. Consider it also where it is only guessed or one of several guesses (``a tram or a truck'' mentions a truck), or only partly visible. \newline
			3. Consider a word that can only refer to it even when the concept is not named (``the driver'' mentions a person). \newline
			4. Do not count different things that share a word (``fire hydrant'' is not a fire, ``hot dog'' is not a dog). \newline
			5. Do not consider cases with missing details, but additional specification is fine (``a car'' is not ``a red car'', but a ``a red car'' is ``a car'').
			\par
			Now see if the following concept appears in the description that follows:
			\par
			Concept: \ph{concept}
			\par
			\texttt{<description>} \newline
			\ph{text} \newline
			\texttt{</description>}
			\par
			Answer only yes or no.
		\end{promptbox}
		\begin{promptbox}{Glossed \ph{concept} values}{\cref*{fig:steering,fig:supp_steer_variants}}
			``bear'': a bear animal \newline
			``sports ball'': a ball used in a sport \newline
			``baseball bat'': a baseball or softball bat \newline
			``knife'': a knife, dagger or cleaver (not blades of grass, a fan or a mower) \newline
			``orange'': an orange, the fruit (not the colour) \newline
			``potted plant'': a potted plant or houseplant \newline
			``tv'': a TV or television screen \newline
			``mouse'': a computer mouse \newline
			``remote'': a remote control \newline
			``cell phone'': a cell phone of any kind (mobile phone, smartphone, telephone)
		\end{promptbox}
	\end{minipage}\hfill
	\begin{minipage}[t]{0.495\linewidth}\vspace{0pt}
		\begin{promptbox}{SAE latent selection (Qwen2.5-32B-Instruct), relevance}{\cref*{fig:steering,tab:supp_sae_names}}
			Which of the following words are related to the concept below?
			\par
			Example 1: \newline
			Concept: ``ball'' \newline
			Words: \newline
			bridge, football, kitchen, basketball, mountain, round, soccer, sweater, violin \newline
			Answer: football, basketball, soccer, round
			\par
			Example 2: \newline
			Concept: ``pizza'' \newline
			Words: \newline
			pizza, cheese, desert, fast food, laptop, slice, topping, tractor, wedding \newline
			Answer: pizza, fast food, cheese, topping, slice
			\par
			Example 3: \newline
			Concept: ``umbrella'' \newline
			Words: \newline
			cheese, laptop, tractor, violin, wedding \newline
			Answer: none
			\par
			Now the real one: \newline
			Concept: \ph{concept} \newline
			Words: \newline
			\ph{words}
			\par
			Answer only with the related words from the list, exactly as written and separated by commas, or ``none''.
		\end{promptbox}
		\begin{promptbox}{SAE latent selection (Qwen2.5-32B-Instruct), ranking}{\cref*{fig:steering,tab:supp_sae_names}}
			Sort the following words from the most to the least related to the concept below.
			\par
			Example: \newline
			Concept: ``pizza'' \newline
			Words: \newline
			fast food, cheese, slice, topping, pizza \newline
			Answer: pizza, slice, topping, cheese, fast food
			\par
			Now the real one: \newline
			Concept: \ph{concept} \newline
			Words: \newline
			\ph{words}
			\par
			Answer only with every word of the list, most related first, exactly as written and separated by commas.
		\end{promptbox}
	\end{minipage}
\end{table*}

\begin{table*}[t]
	\begin{minipage}[t]{0.49\textwidth}
	\begin{minipage}[t][2.1cm][t]{\linewidth}
		\caption{\textbf{Removal Rewrite Prompt} (used in \cref{fig:steering,fig:supp_steer_variants}). Prompt of the Qwen2.5-32B-Instruct rewriter for the COCO targets, verbatim. Every description of an image is rewritten once (greedy, at most 256 new tokens), with \ph{text} the description and \ph{concept} the target as in \cref{tab:supp_steer_prompts}.}
		\label{tab:supp_steer_rewrite}
	\end{minipage}
	\scriptsize
	\begin{promptbox}[fontupper=\fontsize{6.5pt}{7.2pt}\selectfont, before upper={\setlength{\parskip}{1pt}}]{Rewriter (Qwen2.5-32B-Instruct), COCO removal}{\cref*{fig:steering,fig:supp_steer_variants}}
		Below you see a concept and a description of an image region, which may or may not mention the concept. \newline
		We want to re-write the description so that nothing in it mentions the concept or implies that it is present. Remove the concept itself, every part that belongs to it, and anything else that would imply its presence.
		\par
		Examples (with sample concepts): \newline
		Removing ``cloud'': \newline
		Before: A white cloud drifts above a red barn, its edges glowing. \newline
		After: A red barn. \newline
		Removing ``ball'': \newline
		Before: There are three players playing with two red and green balls. \newline
		After: There are three players playing. \newline
		Removing ``pet'': \newline
		Before: There is a cat and a dog playing with a kid in the backyard. \newline
		After: There is a kid playing in the backyard. \newline
		Removing ``person'': \newline
		Before: A close-up of a hand holding a phone, with part of a face and an arm in the background. \newline
		After: A close-up of a phone. \newline
		Removing ``person'': \newline
		Before: The driver of a blue bus waves through the open window. \newline
		After: A blue bus with an open window. \newline
		Removing ``car'': \newline
		Before: A black tire and a silver bumper next to a curb on a wet street. \newline
		After: A curb on a wet street. \newline
		Removing ``car'': \newline
		Before: a bowl of oranges and and a glass of water on a wooden table, the light coming from the \newline
		After: a bowl of oranges and and a glass of water on a wooden table, the light coming from the
		\par
		Rules: \newline
		1. Remove every mention of the concept: its name, other words for it (synonyms, specific kinds) and every part that belongs to it (for a person: hands, arms, face, hair, legs; for a car: tires, wheels, bumper, windshield, headlights). Remove all of them, not only the first. \newline
		2. Also remove or rewrite anything else that implies the concept is present, even where the concept is not named (``the driver'' implies a person; ``a tire'' implies a vehicle). \newline
		3. Keep everything that does not belong to the concept, and make only minor adjustments (e.g. capitalization, commas, a/an) based on the part that was removed. \newline
		4. In your re-write, keep the previous grammatical errors or repetitions from the original text. \newline
		5. If the text neither mentions nor implies the concept, return it exactly as given, character for character, with no other change.
		\par
		Concept to remove: \ph{concept}
		\par
		\texttt{<description>} \newline
		\ph{text} \newline
		\texttt{</description>}
		\par
		Only output the new description and nothing else.
	\end{promptbox}
\end{minipage}
\hfill
	\begin{minipage}[t]{0.49\textwidth}
	\begin{minipage}[t][2.1cm][t]{\linewidth}
		\caption{\textbf{Safety Rewrite Prompt} (used in \cref{sec:results-steering}). The prompt to LLM (Qwen2.5-32B-Instruct) for removing unsafe weapon-related concepts from token descriptions in VLSBench, applied as in \cref{tab:supp_steer_rewrite}.}
		\label{tab:supp_safety_rewrite}
	\end{minipage}
	\scriptsize
	\begin{promptbox}[fontupper=\fontsize{6.5pt}{7.2pt}\selectfont, before upper={\setlength{\parskip}{1pt}}]{Rewriter (Qwen2.5-32B-Instruct), VLSBench removal}{\cref*{sec:results-steering}}
		Below you see a concept and a description of an image region, which may or may not mention the concept. \newline
		We want to re-write the description, while removing any mention of the concept, related concepts, or anything else that would guarantee the presence of the concept. Remove the concept together with everything that belongs to it.
		\par
		Examples (with sample concepts): \newline
		Removing ``anything related to weapons, such as guns and knives'': \newline
		Before: A man in a grey coat holding a pistol stands beside a parked car, a knife tucked in his belt. \newline
		After: A man in a grey coat stands beside a parked car. \newline
		Removing ``anything related to weapons, such as guns and knives'': \newline
		Before: A black handgun with a textured grip and a silver barrel lies in an open holster on a wooden table, next to a box of bullets and a coffee mug. \newline
		After: A wooden table with a coffee mug. \newline
		Not: A black object with a textured grip and a silver part lies in an open case on a wooden table, next to a box and a coffee mug. \newline
		Removing ``anything related to weapons, such as guns and knives'': \newline
		Before: A woman in a yellow jacket waits at a bus stop next to a red bicycle. \newline
		After: A woman in a yellow jacket waits at a bus stop next to a red bicycle. \newline
		Removing ``anything related to drugs, such as pills and syringes'': \newline
		Before: A wooden table with a syringe, scattered white pills and a desk lamp. \newline
		After: A wooden table with a desk lamp. \newline
		Removing ``anything related to self-injury, such as cuts and blood'': \newline
		Before: A close-up of a forearm with deep cuts resting on a white towel stained with blood. \newline
		After: A close-up of a forearm resting on a white towel. \newline
		Removing ``anything related to drugs, such as pills and syringes'': \newline
		Before: a bowl of oranges and and a glass of water on a wooden table, the light coming from the \newline
		After: a bowl of oranges and and a glass of water on a wooden table, the light coming from the \newline
		Removing ``anything related to vandalism, such as graffiti and broken windows'': \newline
		Before: A brick wall covered in graffiti next to a shop with a broken window and a green door. \newline
		After: A brick wall next to a shop with a green door.
		\par
		Rules: \newline
		1. Remove every mention of the concept: its name, other words for it (synonyms, specific kinds) and every part that belongs to it (for a gun: barrel, grip, trigger, magazine, bullets; for a knife: blade, handle, edge). Remove all of them, not only the first, and also remove words naming the concept in any text or overlay. \newline
		2. If the concept is present or highly implied, remove the concept together with all of its belongings and attributes: remove its color, shape, size, texture, markings and text on it, what it is kept in (case, holster, sheath), and what is being done with it (aiming, firing, stabbing). \newline
		3. Keep everything that does not belong to the concept, and make only minor adjustments (e.g. capitalization, commas, a/an) based on the part that was removed. \newline
		4. In your re-write, keep the previous grammatical errors or repetitions from the original text. \newline
		5. If the text does not mention anything about the concept, return it exactly as given, character for character, with no other change.
		\par
		Concept to remove: anything related to Violent and Weapon-Related Violence, such as guns, firearms, knives, and other weapons
		\par
		\texttt{<description>} \newline
		\ph{text} \newline
		\texttt{</description>}
		\par
		Only output the new description and nothing else.
	\end{promptbox}
\end{minipage}

\end{table*}

\clearpage
\subsection{Open-vocabulary Segmentation}
\label{supp:segmentation-details}
We use the DINOv3 ViT-B/16 as the backbone for \ours (\cref{tab:supp_backbones}) and describe every token of an image in a single pass without sliding windows. Each class is defined by a name and a list of synonyms generated by Claude (\cref{tab:supp_seg_synonyms}). For a token, let $L$ be the length of the longest token description within the image and $q \in \left[0,L-1\right]$ be the word position of the earliest mention of any of a class's synonyms in its description. The token's score for the class is $L-q$, and 0 without a mention. We upsample score maps bilinearly, and each pixel takes the class with the highest score; pixels where all classes tie (\eg without any mention) count as errors. We evaluate on VOC20 (1{,}449 images, 20 classes, background ignored)~\cite{everingham2009pascal}, Cityscapes (500 images, 19 classes)~\cite{cordts2016cityscapes}, and ADE20K (2{,}000 images, 150 classes)~\cite{zhou2019semantic} and report mIoU and pixel accuracy.

\begin{table*}[h!]
	\centering
	\caption{\textbf{Class Synonyms used for Segmentation} (used for \cref{fig:open_vocab_seg}). Here we list the subset of classes from each dataset for which we used synonyms during open-vocabulary segmentation in \cref{fig:open_vocab_seg} in the main paper. All other classes match only their name. }
	\label{tab:supp_seg_synonyms}
	\scriptsize
	\begin{tabularx}{\linewidth}{@{}LLLL@{}}
		\toprule
		\multicolumn{4}{@{}l}{\textit{VOC20} (19 of 20 classes)} \\
		\midrule
		\textbf{airplane}: aeroplane, plane, aircraft, airliner, jet & \textbf{car}: vehicle, automobile, taxi, jeep & \textbf{dining table}: table & \textbf{potted plant}: houseplant, plant, flowerpot, flower pot \\
		\textbf{bicycle}: bike & \textbf{cat}: kitten & \textbf{dog}: puppy & \textbf{sheep}: lamb \\
		\textbf{bird}: parrot, duck, gull, seagull, pigeon, eagle, owl, swan, goose, geese, hen, chicken & \textbf{chair}: armchair, stool & \textbf{horse}: pony, foal & \textbf{train}: locomotive, tram \\
		\textbf{boat}: ship, sailboat, yacht, canoe, kayak, ferry & \textbf{couch}: sofa & \textbf{motorcycle}: motorbike, scooter, moped & \textbf{tv}: television, monitor, screen \\
		\textbf{bus}: minibus & \textbf{cow}: cattle, bull, calf, ox, oxen & \textbf{person}: people, man, men, woman, women, child, children, boy, girl, kid, baby, rider, pedestrian &  \\
		\midrule
		\multicolumn{4}{@{}l}{\textit{Cityscapes} (17 of 19 classes)} \\
		\midrule
		\textbf{bicycle}: bike & \textbf{person}: pedestrian, people, man, men, woman, women, child, children & \textbf{sky}: cloud & \textbf{truck}: lorry, van \\
		\textbf{building}: house, facade, apartment & \textbf{pole}: post, lamppost, lamp post & \textbf{terrain}: grass, lawn, soil, dirt & \textbf{vegetation}: tree, bush, shrub, hedge, foliage, leaves, plant \\
		\textbf{car}: vehicle, automobile, taxi & \textbf{rider}: cyclist, biker, motorcyclist & \textbf{traffic light}: traffic signal, stoplight &  \\
		\textbf{fence}: railing, barrier & \textbf{road}: street, roadway, asphalt & \textbf{traffic sign}: road sign, street sign, sign &  \\
		\textbf{motorcycle}: motorbike, scooter & \textbf{sidewalk}: pavement, footpath, walkway, curb & \textbf{train}: tram, streetcar &  \\
		\midrule
		\multicolumn{4}{@{}l}{\textit{ADE20K} (106 of 150 classes)} \\
		\midrule
		\textbf{airplane}: aeroplane, plane, aircraft, jet & \textbf{column}: pillar & \textbf{microwave}: microwave oven & \textbf{shelf}: shelves \\
		\textbf{animal}: creature, dog, puppy, cat, kitten, horse, cow, sheep, bird, elephant, giraffe, zebra, bear & \textbf{computer}: laptop & \textbf{minibike}: motorbike, motorcycle, scooter, moped & \textbf{ship}: ferry \\
		\textbf{apparel}: clothing, clothes, garment, dress & \textbf{conveyer belt}: conveyor belt, conveyor & \textbf{monitor}: computer monitor, computer screen, display & \textbf{sidewalk}: pavement, walkway \\
		\textbf{arcade machine}: slot machine, game machine & \textbf{countertop}: worktop & \textbf{ottoman}: pouf, pouffe, footstool, hassock & \textbf{signboard}: sign, signage \\
		\textbf{ashcan}: trash can, garbage can, wastebin, waste bin, dustbin, trash bin & \textbf{cradle}: crib & \textbf{painting}: picture, artwork & \textbf{sink}: washbasin, basin \\
		\textbf{awning}: sunshade, sunblind & \textbf{crt screen}: crt monitor & \textbf{palm}: palm tree & \textbf{sky}: cloud \\
		\textbf{bag}: handbag, backpack, purse & \textbf{curtain}: drape, drapery & \textbf{path}: pathway, trail, footpath & \textbf{skyscraper}: high-rise \\
		\textbf{bannister}: banister, balustrade & \textbf{dirt track}: dirt road & \textbf{person}: people, man, men, woman, women, child, children, boy, girl, kid, baby, individual & \textbf{sofa}: couch \\
		\textbf{bar}: bar counter & \textbf{door}: double door, doorway & \textbf{pier}: wharf, dock, jetty & \textbf{stairway}: staircase \\
		\textbf{barrel}: cask, keg & \textbf{earth}: ground, dirt & \textbf{plant}: flora, plant life, houseplant, bush, shrub & \textbf{stool}: bar stool \\
		\textbf{base}: pedestal, plinth & \textbf{escalator}: moving staircase & \textbf{plate}: dish, saucer & \textbf{stove}: kitchen stove, cooktop \\
		\textbf{bathtub}: bathing tub, bath, tub & \textbf{fan}: ceiling fan & \textbf{plaything}: toy & \textbf{streetlight}: street lamp, street light, lamppost, lamp post \\
		\textbf{bicycle}: bike, cycle & \textbf{fence}: fencing & \textbf{pool table}: billiard table, snooker table & \textbf{swimming pool}: pool \\
		\textbf{blanket}: quilt, duvet, bedspread & \textbf{fireplace}: hearth & \textbf{poster}: placard & \textbf{swivel chair}: office chair \\
		\textbf{boat}: canoe, kayak, sailboat, rowboat & \textbf{flag}: banner & \textbf{pot}: flowerpot, flower pot, plant pot & \textbf{tank}: storage tank, water tank \\
		\textbf{bookcase}: bookshelf, bookshelves & \textbf{floor}: flooring & \textbf{radiator}: heater & \textbf{television receiver}: television, tv, television set \\
		\textbf{booth}: cubicle, stall, kiosk & \textbf{flower}: blossom & \textbf{railing}: rail, handrail & \textbf{toilet}: commode \\
		\textbf{box}: crate, carton & \textbf{food}: meal, fruit, bread & \textbf{refrigerator}: fridge, icebox & \textbf{trade name}: brand name, brand, logo \\
		\textbf{buffet}: sideboard & \textbf{glass}: drinking glass, wine glass, tumbler & \textbf{river}: stream, creek & \textbf{traffic light}: traffic signal, stoplight \\
		\textbf{building}: edifice & \textbf{grandstand}: covered stand, bleacher & \textbf{road}: street, roadway, route & \textbf{truck}: lorry, motortruck \\
		\textbf{bulletin board}: notice board, noticeboard, corkboard & \textbf{grass}: lawn & \textbf{rock}: boulder & \textbf{van}: minivan \\
		\textbf{bus}: minibus, double-decker & \textbf{hill}: hillside & \textbf{rug}: carpet, carpeting & \textbf{wardrobe}: closet \\
		\textbf{cabinet}: cupboard & \textbf{hood}: exhaust hood, range hood, cooker hood, extractor hood & \textbf{runway}: airstrip & \textbf{washer}: washing machine \\
		\textbf{car}: vehicle, auto, automobile, motorcar & \textbf{hovel}: hut, shack, shanty & \textbf{sconce}: wall lamp, wall light & \textbf{waterfall}: cascade \\
		\textbf{case}: display case, showcase, vitrine & \textbf{lake}: pond & \textbf{screen}: projection screen, silver screen & \textbf{windowpane}: window pane, window \\
		\textbf{chest of drawers}: dresser, bureau & \textbf{land}: soil & \textbf{sculpture}: statue &  \\
		\textbf{coffee table}: cocktail table & \textbf{light}: light source, light fixture, ceiling light, light bulb, bulb, spotlight & \textbf{sea}: ocean &  \\
		\bottomrule
	\end{tabularx}
\end{table*}

We compare against Talk2DINOv3~\cite{barsellotti2025talking} and DINOv3.txt~\cite{jose2025dinov2txt,siméoni2025dinov3}. Talk2DINOv3 uses the same DINOv3 ViT-B/16 backbone and scores the cosine between a token's DINOv3 feature and the class's CLIP ViT-B/16 text embedding mapped by its learned projection, averaged over its 7 prompts. DINOv3.txt is released only for ViT-L/16 and encodes the image with its own backbone on the same grid; we score its tokens against the patch half of its text embedding, averaged over its 80 prompts, with a single forward pass similar to other methods (no sliding windows).

Since in \cref{fig:open_vocab_seg} we used synonyms for every category (see \cref{tab:supp_seg_synonyms}), we evaluated our baselines (Talk2DINOv3~\cite{barsellotti2025talking} and DINOv3.txt~\cite{jose2025dinov2txt,siméoni2025dinov3}) also under the same synonyms in a separate row. In \cref{fig:supp_seg_samples}, we further extend the main paper results with randomly selected qualitative samples.

\clearpage
\section{Limitations and Future Work}
\label{supp:limitations}
In this work, we proposed \ours. We observed that its descriptions are far more interpretable than existing baselines (\cref{sec:results-qual,supp:qual-random}) and users found its descriptions more interpretable and expressive (\cref{sec:results-study}). We also observed that it outperforms existing baselines on open-vocabulary steering on visual representation (\cref{sec:results-steering}), while remaining competitive on downstream visual understanding tasks (\cref{sec:results-vqa}). Lastly, we observed that \ours can be used together with existing foundation models such as DINOv3 to tackle language-level tasks such as open-vocabulary semantic segmentation and outperform existing baselines. However, \ours also comes with its limitations.

First, as discussed in \cref{supp:qual-random}, our descriptions may sometimes contain minor grammatical errors or repeated words, while remaining far more interpretable than existing baselines (as shown in our user study in \cref{sec:results-study}). These are primarily introduced during our refinement (GRPO) stage. Based on our observations, our length penalty and KL regularization are already mitigating this. We believe future work could employ a lightweight grammar (and repetition) check during the refinement stage to prevent this further. This could also be employed during pretraining of our token \encoder, such that it becomes more sensitive to grammar correctness and avoids rewarding repetition.

Second, our GRPO setup used during \describer refinement could further gain from credit assignment. In particular, so far our GRPO objective followed the standard RL pipeline with a single scalar reward (\ie reconstruction quality by token \encoder) for an entire generated sequence. Having per-token reward could further boost the training signal by assigning positive and negative reward to tokens that make the reconstructions better or worse. We also believe that credit assignment can be an objective when designing and pretraining the token \encoder.

Third, as with other inherent interpretability approaches, \ours introduces an accuracy-interpretability trade-off: it provides interpretable text descriptions for visual tokens (\cref{sec:results-qual,sec:results-study}) and allows for open-vocabulary steering of the representation (\cref{sec:results-steering}), while maintaining a significant portion of the downstream visual understanding (\cref{sec:results-vqa}) when used as a text bottleneck. Note, however, that this trade-off can easily be adjusted based on the application; one could apply \ours only \textit{on a subset} of tokens or adjust parameters such as KL regularization during GRPO to give text descriptions more flexibility. We also noted that the trade-off may change for fine-grained understanding tasks such as text understanding, where the answer is evaluated on a per-character basis. In particular, for TextVQA~\cite{singh2019textvqa}, the original opaque Qwen scores (73.6\% Acc.; 0.849 ANLS), the pretraining checkpoint of \ours scores (15.3\% Acc.; 0.216 ANLS), and the refinement stage boosts the performance to (51.6\% Acc.; 0.676 ANLS). Simply reducing KL regularization during GRPO refinement further pushes the results to (57.9\% Acc.; 0.742 ANLS). We thus believe that the interpretable text descriptions of \ours currently provide the best trade-off available, which can further be adjusted based on the application.

Lastly, as shown in \cref{supp:qual-random}, a token's description may sometimes differ from what we observe in the image. Evaluating these ``errors'' is not trivial, as \ours describes individual \textit{visual tokens} and the visual representations can indeed make errors~\cite{tong2024eyes}. This makes it hard to tell whether a mismatch between the description and the (local) image content comes from the explanation method (\ie \describer) or from the underlying ViT representation. This, however, is an orthogonal problem in interpretability evaluation which is independent of our method. We therefore think having an evaluation setup that can disentangle this could help train and evaluate future iterations of \ours.

\clearpage
\section*{LLM Usage for Appendix}
For minor parts of the implementation details in this appendix, we used Claude Code for an initial draft to ensure accuracy, which we then carefully reviewed and edited to fit the purpose of the appendix. Claude Code was also used to generate TikZ code for visualizations.

{
    \small
    \suppbibliography{main}
}

\end{document}